\documentclass[11pt,a4paper]{article}
\usepackage[margin=23mm]{geometry}
\usepackage{algorithm,algpseudocode,needspace}
\usepackage[numbers]{natbib}
\usepackage{xurl}\usepackage{amsmath,amssymb,amsthm,mathtools,enumitem,booktabs,longtable,array,graphicx,microtype,xcolor,hyperref}

\hypersetup{colorlinks=true,linkcolor=blue!45!black,urlcolor=blue!45!black,citecolor=blue!45!black}
\newtheorem{theorem}{Theorem}[section]
\newtheorem{lemma}[theorem]{Lemma}
\newtheorem{proposition}[theorem]{Proposition}
\newtheorem{corollary}[theorem]{Corollary}
\theoremstyle{remark}
\newcommand{\E}{\mathbb E}\newcommand{\Prob}{\mathbb P}
\newcommand{\R}{\mathbb R}\newcommand{\N}{\mathcal N}
\newcommand{\TV}{D_{\mathrm{TV}}}\newcommand{\KL}{D_{\mathrm{KL}}}
\newcommand{\Hel}{D_{\mathrm H}}\newcommand{\Cov}{\operatorname{Cov}}
\newcommand{\tr}{\operatorname{tr}}\newcommand{\Clip}{\operatorname{Clip}}
\newcommand{\ind}{\mathbf 1}
\DeclareMathOperator{\Pois}{Poisson}
\setlist{nosep,leftmargin=*}
\newcommand{\BL}{D_{\mathrm{BL}}}
\def\bfI{{\bf{I}}}

\title{Score-Only Sampling with Squared-Logarithmic Query Complexity}
\author{
Qihui Ge\thanks{School of Mathematical Sciences,
Peking University. Email: \texttt{geqihuigqh@stu.pku.edu.cn}}
\and
Zhihua Zhang\thanks{School of Mathematical Sciences,
Peking University. Email: \texttt{zhzhang@math.pku.edu.cn}}
}
\date{}
\begin{document}
\maketitle
\begin{abstract}
We study sampling using estimates of the scores of Gaussian-smoothed data distributions, with mean-square error measured under the true smoothed distributions. For any target on $\mathbb R^d$ with a known finite second-moment bound $M_2^2$ and any $0<\delta<\frac 14$, we construct a sampler with deterministic query complexity $O\!\left(dL+\min\left\{d,D_*+L\right\}L^2\right)$, 
where $L=\log\frac{ed(1+M_2^2)}{\delta}$ and $D_*\in[1,d]$ bounds the covering parameter at the final noise level. The output has an $O(\delta)$ error in the bounded-Lipschitz distance when the mean-square score errors on the sampling grid, weighted by the noise-variance increments, sum up to $O(\delta^2)$. For fixed $d$ and $M_2$, the query bound is $O(\log^2(1/\delta))$. The sampler anchors its correction at the current observation, slightly enlarges the Gaussian proposal covariance, and clips the correction integrand to a nonpositive interval before applying Poisson randomization. Its analysis combines exponentially small clipping bias, stability with respect to score error, and uniform control of query cost. We also show how to use ambient score estimates to sample on a known affine support, with query complexity governed by its dimension. For approximate support and contamination, we obtain additional error bounds under explicit residual or mixture assumptions. All query bounds include queries made for rejected candidates.
\end{abstract}

\section{Introduction}\label{sec:intro}

Score-based diffusion models employ estimates of the score function (i.e., the gradient of the log density of noisy data) to reverse a Gaussian noising process~\cite{sohldickstein2015,songermon2019,ho2020,songsde2021}.
Starting from an easily sampled Gaussian distribution, the sampler
uses the estimated scores to progressively remove noise and approximate
the target distribution. We study the number of score evaluations required to achieve a given sampling accuracy in bounded-Lipschitz distance.

Letting $U\sim\mu$ be a data point in $\R^d$ and $Z\sim\N(0, \bfI_d)$ be independent Gaussian noise, we write
\[
 X_\lambda=U+\sqrt\lambda Z,\qquad
 p_\lambda=\mu*\N(0,\lambda \bfI_d),\qquad
 S_\lambda(x)=\nabla\log p_\lambda(x).
\]
Here $\lambda$ is the noise variance, $p_\lambda$ the noisy data density, and $S_\lambda(x)$ is called the score. For a Gaussian density with mean $m$ and covariance $\sigma^2 \bfI_d$, the score is $(m-x)/\sigma^2$. Gaussian smoothing makes $p_\lambda$ positive and smooth for every $\lambda>0$, even when the original data lie on a lower-dimensional set or consist of finitely many points. Score matching and denoising objectives provide ways to estimate this family of gradients from noisy data~\cite{hyvarinen2005,vincent2011}.

Generation proceeds by reversing this noising process. At a large variance $T$, the Gaussian noise dominates the data, so $\N(0, T\bfI_d)$ approximates $p_T$ and serves as the initial distribution. At a small positive variance $a$, the noisy data are close to the original target. The sampler connects these endpoints through reverse conditional distributions:
\[
 \underbrace{\N(0, T \bfI_d)}_{\text{directly sampled}}
 \;\approx\;p_T
 \;\longrightarrow\;p_{\lambda_{K-1}}
 \;\longrightarrow\;\cdots
 \;\longrightarrow\;p_a
 \;\approx\;\underbrace{\mu}_{\text{target}},
 \qquad a=\lambda_0<\cdots<\lambda_K=T.
\]
Each reverse conditional distribution must be approximated by only using  estimated score vectors $\widehat S_\lambda(x)$.

We take the score estimates as given and count the number of score evaluations needed to generate one output sample. A single evaluation of the full vector $\widehat S_\lambda(x)\in\R^d$ counts as one query, including evaluations at the current state and all evaluations made during rejected attempts. This computational problem is therefore separate from the statistical problem of learning the scores. The accuracy of the estimates enters through the population mean-square error
\[
 \varepsilon_\lambda^2
 =\E_{X\sim p_\lambda}
   \|\widehat S_\lambda(X)-S_\lambda(X)\|^2.
\]
The mean-square error is measured under the noisy data distribution $p_\lambda$, whereas the sampler generally queries points drawn from other distributions. We therefore need to bound the effect of score errors at the query points on the output law using only the mean-square error under $p_\lambda$.

\subsection{Results and contributions}

For a data point $U \sim \mu$ with a known finite second-moment bound $\E\|U\|^2\le M_2^2$ and an algorithmic accuracy $0<\delta<1/4$, set
\[
 L=\log\frac{ed(1+M_2^2)}{\delta}.
\]

\paragraph{A sampler with squared-logarithmic accuracy dependence.}
We construct a sampler with a deterministic budget of $O(dL^2)$ score queries per sample; for fixed $d$ and $M_2$, this gives $O(\log^2(1/\delta))$ queries. A bound on the target's covering parameter yields the refined query bound
\[
 N_{\mathrm{queries}}
 \le C\bigl[dL+\min\{d,D_*+L\}L^2\bigr].
\]
Here $D_*\in[1,d]$ is a known upper bound on the covering parameter at the final smoothing scale. Section~\ref{sec:main} defines the covering parameter (see  (\ref{eq:cover-dimension})) and states the formal sampling guarantee. Taking $D_*=d$ recovers the basic bound.

\paragraph{An error bound in terms of the original score-learning risk.}
On a grid in Theorem~\ref{cor:accuracy}, with $\eta_k=\lambda_{k+1}-\lambda_k$, the output law $Q$ satisfies
\[
 D_{\mathrm{BL}}(\mu,Q)
 \le \delta+
 C\left(\sum_{k=0}^{K-1}\eta_k\varepsilon_{\lambda_k}^2\right)^{1/2}.
\]
The bounded-Lipschitz distance is the largest difference in expectations over functions whose absolute value and Lipschitz constant are at most one, so it applies to discrete and lower-dimensional targets as well as smooth densities. The first term covers smoothing, initialization, reverse-step approximation and the query cap, while the second aggregates the mean-square score errors, each measured under the true noisy data distribution $p_{\lambda_k}$. If the weighted sum $\sum_k \eta_k\varepsilon_{\lambda_k}^2$ is $O(\delta^2)$, the sampling error is $O(\delta)$.

\paragraph{Sampling according to a known support dimension.}
When the target is supported on a known $r$-dimensional affine space, the sampler requires $O(rL_r^2)$ ambient score-vector queries, where $L_r=\log(er(1+M_2^2)/\delta)$ and $M_2^2$ bounds the intrinsic second moment. We augment the oracle query points with a transverse Gaussian component using a single Gaussian draw reused throughout each trajectory; the same weighted score-error budget applies. We also quantify the additional error for targets near the known space, for conditionally centered and bounded transverse residuals, and for laws containing a small contaminating component. The assumptions and bounds for these extensions, which use integrated score-error control over a noise interval, are stated in Section~\ref{sec:approx}.

\subsection{How the construction gives these bounds}

At each reverse step, the score at the current observation determines the mean of a Gaussian proposal. With exact scores, integration along the segment from the observation to the candidate recovers the log ratio of the reverse conditional density to the proposal density, up to an additive constant independent of the candidate. We inflate the proposal covariance by $1+1/d$ and clip the integrand to a nonpositive interval. The exponential of the clipped integral then lies in $[0,1]$ and can be implemented as an acceptance probability by Poisson randomization using finitely many score evaluations. A guard switches to a single-query Gaussian fallback when the anchor score is too large; if rejection sampling proceeds, the normalized proposal shift is bounded. The guard and Poisson construction give a uniform exponential tail bound for the queries spent on all attempts, allowing a deterministic budget.

For exact scores, Gaussian posterior identities express the reverse-density curvature through a conditional covariance, and bounding the covariance quadratic form in the displacement direction gives exponentially small clipping bias as the relative step size decreases. We handle learned-score error by comparing an exact-score reference query path with the noisy data law and measuring local error in squared Hellinger distance, which compares square roots of densities. Retaining the directional inner product gives a score-error contribution proportional to $\eta\varepsilon_\lambda^2$ after averaging under the true input marginal, and a path inequality sums the local contributions under the true marginals before taking a square root.

Because $\log(T/a)$ is of order $L$ and a relative step size of order $1/(dL)$ suffices to control the accumulated clipping error, reducing the noise variance from $T$ to $a$ takes $O(dL^2)$ steps.
The exponential tail bound on the total query count allows us to impose a deterministic budget of the same order. Section~\ref{sec:local} derives this bound and its refinement in terms of the covering parameter.

\subsection{Related work}

\paragraph{Learning scores and discretizing reverse dynamics.}
Early quantitative analyses linked denoising score estimation to Langevin sampling~\cite{block2020} and established polynomial sampling complexity under smoothness and functional-inequality assumptions~\cite{lee2022}. Later analyses obtained guarantees for more general targets from population $L^2$ score estimates~\cite{lee2023,chenleelu2023,chenchewi2023}, using Gaussian smoothing and stopping at a positive noise level. Benton et al.~\cite{benton2024} used Gaussian posterior structure to obtain nearly dimension-linear convergence bounds, while Li et al.~\cite{li2023} developed discrete-time analyses and accelerated schemes. Among practical samplers, denoising diffusion implicit models (DDIM)~\cite{ddim2021} and learned reverse variances~\cite{nichol2021} shorten generation trajectories, while
DPM-Solver~\cite{lu2022} and UniPC~\cite{zhao2023unipc} use
higher-order methods to solve the diffusion ODE.

\paragraph{High accuracy and randomized acceptance.}
First-order rejection sampling (FORS)~\cite{chen2026}
achieves polylogarithmic query complexity under finite
second moments and mean-square score control.
For fixed $d$ and $M_2$, the general FORS bound is cubic
in $\log(1/\delta)$, compared with the quadratic dependence
obtained here. Appendix~\ref{sec:vp} compares the two
bounds under a common score tolerance. Gatmiry, Chen and Salim~\cite{gatmiry2026} study Gaussian convolutions of bounded-support laws using Lipschitz score estimates and sub-exponential score-error control. Quantized transition diffusion~\cite{qtd2026} combines learned density-ratio information with quantized transitions.
Wainwright~\cite{wainwright2026} adaptively selects the noise levels so that the terminal distribution and all reverse conditionals are strongly log-concave with uniformly bounded condition numbers.

The Poisson construction connects our method to exact diffusion simulation, where rejection and retrospective methods sample suitable diffusion laws from a finite random set of path evaluations~\cite{beskos2005,beskos2006,pollock2016}, and to generalized Poisson estimators in diffusion particle filtering~\cite{fearnhead2008}. In our sampler, randomization implements a clipped correction for one reverse conditional distribution, with both clipping error and the cost of rejected attempts included in the guarantee.

Xun and Price~\cite{xunprice2026} establish lower bounds on the number of noise levels required for diffusion sampling. Wang and Zhang~\cite{wangzhang2026} characterize the trade-off between score accuracy and query complexity for bounded-support distributions under fixed Gaussian smoothing. For sufficiently accurate scores, Chen et al.~
\cite{chen2026tradeoff} achieve a nearly square-root
dependence on dimension when sampling from a
Gaussian-smoothed target. Our focus is the dependence
on accuracy at fixed dimension.

\paragraph{Gaussian estimation and information identities.}
Our local curvature estimates involve posterior quantities familiar from Gaussian estimation: Tweedie's formula relates the marginal score to the posterior mean~\cite{efron2011}, while the I--MMSE identity and its vector extensions relate derivatives of mutual information to estimation error and its covariance~\cite{guo2005,palomar2006}. The geometric analysis uses entropy dissipation under Gaussian convolution, drawing on entropy--Fisher information relations~\cite{stam1959}, the relative de Bruijn identity~\cite{hirata2012}, and the connection between mismatched estimation and relative entropy~\cite{verdu2010}.

\paragraph{Low-dimensional data.}
The role of geometry in learning and generation has been studied through diffusion convergence for manifold-supported laws~\cite{debortoli2022}, score estimation and recovery on low-dimensional data~\cite{chen2023}, and statistical optimality with linear-subspace adaptation~\cite{oko2023}. Spectral truncation and covariance tails are analyzed in~\cite{karimian2026}. We transfer an ambient score-error bound to a sampler on a known affine space. For conditionally centered residuals, the sharper geometric error bound exploits cancellation after Gaussian smoothing, a mechanism related to the moment-cancellation effects studied in~\cite{chenniles2020}.

\paragraph{Organization.}
Section~\ref{sec:main} states the oracle model and sampling guarantees. We construct the reverse kernel in Section~\ref{sec:algorithm} and analyze its error and query complexity in Section~\ref{sec:local}. Sections~\ref{sec:exact} and~\ref{sec:approx} treat exact and approximate affine support, respectively. The appendices contain the longer proofs, a detailed comparison with FORS and examples.

\section{Main results}\label{sec:main}


\subsection{Notation and oracle model}
\label{sec:notation}

For probability measures $P$ and $Q$ on a common metric space, we define the squared Hellinger distance and the total variation (TV) distance by
\[
 \Hel^2(P,Q)=\frac12\int(\sqrt{dP}-\sqrt{dQ})^2,
 \qquad \TV(P,Q)=\frac12\int|dP-dQ|.
\]
The bounded-Lipschitz (BL) distance is
\[
 \BL(P,Q)=\sup_{\|f\|_\infty\le1,\,\mathrm{Lip}(f)\le1}
          |\E_P f-\E_Q f|.
\]

For $P\ll Q$, let $\KL(P\|Q)=\int\log(dP/dQ)dP$ and
$\chi^2(P\|Q)=\int(dP/dQ-1)^2dQ$ be the KL divergence and the chi-squared divergence, with value $+\infty$ otherwise. We will use the inequalities $\Hel^2\le\TV\le\sqrt{2\Hel^2}$ and $\BL\le2\TV$. 

Let $\mathcal L(X)$ denote the law of the random variable $X$. 
The notation $\varphi_\lambda^m$ denotes the density of $\N(0, \lambda \bfI_m)$ with the superscript omitted when the dimension is clear. In dimension zero we take Gaussian factors and their integrals to be one. Constants $c,C>0$ are universal and may change from line to line. We write $A\lesssim B$ or $B\gtrsim A$ when $A\le CB$ for a universal constant, and $A\asymp B$ if the comparison holds in both directions.

For a probability measure $\mu$ on $\R^d$, write
\[
 p_\lambda=\mu*\N(0,\lambda \bfI_d), \qquad
 \lambda>0.
\]
We denote the score function by $S_\lambda=\nabla\log p_\lambda$.
At variance $\lambda$, a query at $x$ returns
$\widehat S_\lambda(x)$, where
$\widehat S_\lambda\colon\R^d\to\R^d$ is a fixed,
finite-valued Borel map. Its mean-square error is
\begin{equation}\label{eq:scoreerror}
 \varepsilon_\lambda^2=
 \int\|\widehat S_\lambda(x)-S_\lambda(x)\|^2p_\lambda(x)\,dx.
\end{equation}
On a finite grid we assume that the mean-square error is finite at each queried level. For an interval $[a,T]$, we require $(\lambda,x)\mapsto\widehat S_\lambda(x)$ to be jointly Borel measurable and $\mathcal E_{a,T}:=\int_a^T\varepsilon_\lambda^2d\lambda<\infty$.

Following \cite[Definition 4.1]{chen2026}, we define the covering parameter by
\begin{equation}\label{eq:cover-dimension}
 D_\lambda(\mu)=1\vee\left[
 \inf_{u\ge0}\left(\log N(\mu;u)+\frac{u^2}{\lambda}\right)\wedge d\right],
\end{equation}
where $N(\mu;u)$ is the Euclidean covering number of $\operatorname{supp}\mu$, and may be infinite. The covering parameter is nonincreasing in $\lambda$ and takes values in $[1,d]$.
Here, $a \vee b=\max\{a, b\}$ and $a \wedge b =\min\{a, b\}$. 

\subsection{Sampling with mean-square score error}
Fix $0<\delta<1/4$ and suppose a finite bound $M_2^2\ge\E\|U\|^2$ is supplied. Set
\begin{equation}\label{eq:common-schedule}
 a=\frac{\delta^2}{64d},\qquad T=\frac{64(1+M_2^2)}{\delta^2},\qquad
 L=\log\frac{ed(1+M_2^2)}{\delta},\qquad D_a(\mu)\le D_*\le d.
\end{equation}
The reverse chain starts at variance $T$ and stops at $a$. We choose $T$ large and $a$ small so that $p_T$ is close to the initial Gaussian law $\mathcal N(0, T \bfI_d)$ and $p_a$ is close to the target $\mu$. We take $D_*=d$ if no sharper covering estimate is available.

\begin{theorem}[Sampling with inexact scores]\label{cor:accuracy}\label{cor:cover-rate}
Under \eqref{eq:common-schedule}, set
\[
 F=d+L\min\{d,D_*+L\},\qquad
 K=\lceil C_*FL\rceil,\qquad
 \lambda_k=a(T/a)^{k/K},\quad \eta_k=\lambda_{k+1}-\lambda_k.
\]
For a sufficiently large universal $C_*$, Algorithm~\ref{alg:kernel}, initialized at $\N(0, T \bfI_d)$ and run backwards on this grid with budget \eqref{eq:budget} and $\zeta=\delta/16$, returns a law $Q$ satisfying
\begin{align}
 \BL(\mu,Q)&\le\delta+C\left(\sum_{k=0}^{K-1}\eta_k\varepsilon_{\lambda_k}^2\right)^{1/2},\label{eq:BL}\\
 N_{\mathrm{queries}}&\le C\bigl[dL+\min\{d,D_*+L\}L^2\bigr]
 \quad\text{deterministically}.\label{eq:complexity}
\end{align}
The choice $K=\lceil C_*dL^2\rceil$ also gives \eqref{eq:BL} with $O(dL^2)$ queries.
\end{theorem}
\paragraph{Remark}
In \eqref{eq:BL}, $\delta$ is the error budget for the sampler itself, while $C(\sum_{k=0}^{K-1}\eta_k\varepsilon_{\lambda_k}^2)^{1/2}$ measures the additional error caused by inexact scores. Thus exact scores give $D_{\mathrm{BL}}(\mu,Q)\le\delta$.

The total $N_{\mathrm{queries}}$ for one sample counts each evaluation of the full vector $\widehat S_\lambda(x)\in\mathbb R^d$ as one query. The count includes all anchor queries and all evaluations made during rejected attempts.

For fixed $d$ and $M_2$, we have $L=\log(1/\delta)+O(1)$ as $\delta\downarrow0$, so \eqref{eq:complexity} gives $N_{\mathrm{queries}}=O(\log^2(1/\delta))$. The dependence on dimension and the second-moment bound is explicit in \eqref{eq:complexity} and the definition of $L$. With estimated scores, $\sum_k\eta_k\varepsilon_{\lambda_k}^2=O(\delta^2)$ suffices for an overall error of $O(\delta)$.

Section~\ref{sec:local} explains how the two terms in the query bound arise from the choice of grid, with detailed estimates in Appendix~\ref{app:v2-analysis}. The term $dL$ keeps the steps small enough for the Gaussian changes of measure, while the term involving the covering parameter controls the accumulated clipping bias. Under the posterior covariance condition \eqref{eq:cov-extra}, Corollary~\ref{cor:structured} reduces the query bound to $O((d+L)L)$.

\subsection{Sampling on an affine subspace}

When the target is supported on a known affine space, we can sample in intrinsic coordinates, but the oracle error is measured under a full-dimensional smoothed law. To transfer the error bound to intrinsic coordinates, we add Gaussian noise in the orthogonal directions before querying the ambient score.
Write $E=b_0+\operatorname{im}V$, where $V^TV= \bfI_r$, $V^Tb_0=0$ and $1\le r\le d$. And $\operatorname{im}V:=\{V v\colon v \in \R^r  \}$ represents the image space of $V$. Choose the columns of $W$ to form an orthonormal basis of $(\operatorname{im}V)^\perp$.

\begin{theorem}[Exact affine support]\label{exact:cor:rank-rate}
Suppose $U=b_0+VZ\sim\mu$, $\nu=\mathcal L(Z)$, and a finite bound $M_2^2\ge\E\|Z\|^2$ is supplied. For $0<\delta<1/4$, set $L_r=\log(er(1+M_2^2)/\delta)$. There is a finite geometric grid and a sampler with output $\widehat U\in E$ such that
\begin{align}
 \BL(\mathcal L(\widehat U),\mu)
 &\le\delta+C\left(\sum_k\eta_k\varepsilon_{\lambda_k}^2\right)^{1/2},\label{exact:eq:rank-accuracy}\\
 N_{\mathrm{queries}}&\le CrL_r^2
 \quad\text{deterministically}.\label{exact:eq:rank-cost}
\end{align}
The sampler uses one ambient score-vector query per latent query and one frozen $G\sim\N(0,\bfI_{d-r})$ per output trajectory. If $D_a(\nu)\le D_*^\nu\le r$ is supplied at $a=\delta^2/(64r)$, the query bound improves to $C[rL_r+\min\{r,D_*^\nu+L_r\}L_r^2]$.
\end{theorem}
The sampler keeps the transverse Gaussian vector fixed throughout a trajectory. Since the error bound averages over that vector, we need no uniform bound over individual draws. Section~\ref{sec:exact} constructs the ambient queries and proves the theorem. If $r=0$, the affine space consists of a single point, which the sampler returns without an oracle call.

\paragraph{Extensions to approximate affine support.}
When the target is not supported on $E$, projection onto $E$ can change the score even in the retained coordinates. To allow for a randomly shifted noise grid, we assume access to $\widehat S_\lambda$ at any variance $\lambda\in[a,T]$ and measure the score error by $\mathcal E_{a,T}=\int_a^T\varepsilon_\lambda^2\,d\lambda$. With $a,T,L$ as in \eqref{eq:geometric-parameters}, the samplers in Section~\ref{sec:approx} use $O(rL^2)$ ambient score queries.

Theorem~\ref{sub:thm:main} bounds the projection error in terms of the second moment of the residual, while Theorem~\ref{cor:centered-rate} gives a sharper bound for bounded, conditionally centered residuals. Theorem~\ref{thm:contamination} controls the effect of contamination without requiring the outliers to lie near $E$.

\section{The rejection sampler}\label{sec:algorithm}

The score at the current observation determines the center of the Gaussian proposal, while the acceptance test uses scores at Poisson marks along the segment from the observation to the candidate.

\subsection{The reverse transition and the proposal}

For a reverse step that reduces the noise variance from $\lambda+\eta$ to $\lambda$, let
\[
 X=U+\sqrt\lambda Z,\qquad Y=X+\sqrt\eta Z',\qquad
 \rho_y=\mathcal L(X\mid Y=y),
\]
where $U\sim\mu$, and the standard Gaussian vectors $Z$ and $Z'$ are independent of one another and of $U$. Bayes' rule gives the conditional density
\[
 \rho_y(x)\propto p_\lambda(x)\exp\left(-\frac{\|x-y\|^2}{2\eta}\right).
\]
To choose the scale of the Gaussian proposal, we condition further on $U=u$, which gives
\[
X\mid(Y=y,U=u)
\sim
\mathcal N\left(
\frac{\lambda y+\eta u}{\lambda+\eta},
\frac{\lambda\eta}{\lambda+\eta} \bfI_d
\right).
\]
We slightly inflate this conditional covariance to introduce a negative quadratic term in the log correction. Set
\begin{equation}\label{eq:params}
 s=\frac{\eta}{\lambda+\eta},\quad v=\lambda s, \quad
 \alpha=\frac1d,\quad \gamma=1+\alpha,\quad \ell=\frac{\alpha}{\gamma v}.
\end{equation}
For an observation $y$, set $\widehat c=\widehat S_\lambda(y)$ and take $\widehat q_y=\N(y+\gamma v\widehat c,\gamma v \bfI_d)$ as the proposal. For a candidate $x$, write $r=x-y$ and $A=\ell\|r\|^2$. Along the segment parameterized by $t\in(0,1)$, define
\begin{align}
 \widehat W_y(x,t)
 &=\langle r,\widehat S_\lambda(y+tr)-\widehat c\rangle
   -t\|r\|^2\left(\frac1\eta-\frac1{\gamma v}\right),\label{eq:algorithm-W}\\
 \widehat w_y(x,t)&=\Clip_{[-tA,0]}\widehat W_y(x,t).\nonumber
\end{align}
Here $\Clip_{[a,b]}$ denotes projection onto $[a,b]$. To derive the correction before clipping, suppose the scores are exact. Write $c=S_\lambda(y)$ and $q_y=\N(y+\gamma vc,\gamma v \bfI_d)$, and let $W_y$ denote the first expression in \eqref{eq:algorithm-W} with $\widehat S_\lambda=S_\lambda$. Integrating along the segment gives
\[
q_y(x)\exp\left(\int_0^1 W_y(x,t)\,dt\right)
\propto\rho_y(x).
\]
Before using the correction from $q_y$ to $\rho_y$ in the acceptance test, we clip the integrand.

To see how the proposal covariance affects clipping, put $q_{0,y}=\N(y,\gamma v \bfI_d)$ and $h_y=\log\rho_y-\log q_{0,y}$. Inflating the covariance contributes the negative isotropic term in
\[
\nabla^2 h_y(x)
=
\frac{\operatorname{Cov}(U\mid X=x)}{\lambda^2}
-\ell \bfI_d.
\]
Because the conditional covariance is positive semidefinite, $W_y(x,t)\ge -tA$ and the lower cutoff leaves $W_y(x,t)$ unchanged for exact scores. The upper cutoff at zero ensures that the exponential is at most one. With estimated scores, clipping at both endpoints gives
\[
e^{-A/2}
\le
\exp\left(\int_0^1\widehat w_y(x,t)\,dt\right)
\le 1.
\]
Algorithm~\ref{alg:kernel} implements the acceptance test by Poisson randomization. We choose $\alpha=1/d$ to keep the typical Poisson intensity bounded as the dimension grows. If the guard condition holds, the sampler returns after the anchor query. Otherwise, the guard bounds the normalized proposal shift, allowing us to control the cost of repeated attempts.

\begin{algorithm}[htbp]
\caption{Guarded one-sided score kernel}\label{alg:kernel}
\begin{algorithmic}[1]
\Require Observation $y\in\R^d$, $\lambda,\eta>0$, score oracle $\widehat S_\lambda$.
\State Compute $s,v,\alpha,\gamma,\ell$ from \eqref{eq:params}.
\State Query and cache $\widehat c=\widehat S_\lambda(y)$.
\If{$\sqrt v\|\widehat c\|>2$}
  \State Draw $x\sim\N(y+v\widehat c, v \bfI_d)$ and \Return $x$.
\EndIf
\Loop
  \State Draw $x\sim\N(y+\gamma v\widehat c,\gamma v \bfI_d)$.
  \State Set $r=x-y$ and $A=\ell\|r\|^2$.
  \If{$A=0$} \State \Return $x$. \EndIf
  \State Draw $J\sim\Pois(A/2)$.
  \State Draw independent $T_j$ with density $2t\ind_{(0,1)}(t)$, $1\le j\le J$.
  \State For each $1\le j \le J$, query $\widehat S_\lambda(y+T_jr)$ and compute $\widehat w_y(x,T_j)$ from \eqref{eq:algorithm-W}.
  \State Set $P_{\mathrm{acc}}=\prod_{j=1}^J[1+\widehat w_y(x,T_j)/(T_jA)]$.
  \State Draw $U_0\sim\operatorname{Unif}[0,1]$, independently.
  \If{$U_0\le P_{\mathrm{acc}}$} \State \Return $x$. \EndIf
\EndLoop
\end{algorithmic}
\end{algorithm}
In Algorithm~\ref{alg:kernel} the empty product equals one. We denote the output kernel by $\widehat K_{\lambda,\eta}(y,\cdot)$. After a rejection the sampler draws a new candidate but reuses the cached score at the anchor.

\subsection{Acceptance identity and local accuracy}

As in FORS~\cite{chen2026}, Poisson randomization lets us implement the acceptance test without evaluating the score integral explicitly. If $A=0$, the integrand
vanishes and the candidate is accepted immediately. For $A>0$, condition on $x,y$ and let $\tau$ have density $2t\ind_{(0,1)}(t)$. The Poisson generating function gives
\begin{align*}
 \E\prod_{j=1}^J
 \left(1+\frac{\widehat w_y(x,T_j)}{T_jA}\right)
 &=\exp\left( \frac A2\E_\tau
 \frac{\widehat w_y(x,\tau)}{\tau A} \right)\\
 &=\exp\left(\int_0^1\widehat w_y(x,t)\,dt\right).
\end{align*}
Each factor is in $[0,1]$, and averaging over the marks gives an acceptance probability between $e^{-A/2}$ and one. The last equality follows because the mark density $2t$ cancels the factor $t$ in the denominator. Although we can test the factors sequentially and stop at the first rejection, the query bound counts all $J$ evaluations.

\begin{lemma}[One-step stability]\label{thm:local}
There are universal constants $c_0,c_1,C_1>0$ such that, if $0<s\le c_0/d$, Algorithm~\ref{alg:kernel} satisfies
\begin{equation}\label{eq:local}
 \E_{Y\sim p_{\lambda+\eta}}
 \Hel^2\bigl(\rho_Y,\widehat K_{\lambda,\eta}(Y,\cdot)\bigr)
 \le C_1 v\varepsilon_\lambda^2
       +C_1\exp\left(-\frac{c_1}{ds}\right).
\end{equation}
\end{lemma}

Section~\ref{sec:local} derives the local error bound and
explains how it combines with the query estimates below.
The complete proof of Theorem~\ref{cor:accuracy} appears in
Appendix~\ref{app:v2-analysis-schedule}.
\Needspace{10\baselineskip}
\subsection{Query cost}
To account for rejected attempts, we bound an exponential moment of the query count for one reverse step uniformly over the input state and the score field. The resulting tail bound controls the change in the output law, measured in total variation, when we cap the number of queries for the full chain.

\begin{lemma}[Query cost]\label{thm:cost}
Let $N_y$ count all score-vector queries used by Algorithm~\ref{alg:kernel}, including its cached anchor query. There is a universal $\theta_0>0$ such that
\begin{equation}\label{eq:costmgf}
 \sup_{d,\lambda,\eta,y,\widehat S_\lambda}
 \E[e^{\theta_0N_y}]\le4.
\end{equation}
The supremum is over positive noise variances and finite-valued Borel score functions. One may take $\theta_0=1/128$. Moreover, $\sup\E N_y<56$.
\end{lemma}
The mark count and the acceptance event in a single attempt need not be independent. Appendix~\ref{app:v2-cost} therefore computes the contributions of accepted and rejected attempts to the exponential moment separately.

\begin{corollary}\label{cor:cap}
Fix $0<\zeta<1$. For any sequential use of Algorithm~\ref{alg:kernel} for $K$ steps, with arbitrary visited states and fresh internal randomness, let $N_{\mathrm{tot}}$ be its uncapped total score-query count. Then
\[
 \Prob\left(N_{\mathrm{tot}}>\theta_0^{-1}(K\log4+\log(1/\zeta))\right)\le\zeta.
\]
Consequently, the algorithm may impose the deterministic budget
\begin{equation}\label{eq:budget}
 B_{K,\zeta}=\left\lceil\theta_0^{-1}(K\log4+\log(1/\zeta))\right\rceil
\end{equation}
and stop the entire trajectory if the next anchor query or candidate batch would exceed this budget, returning a prescribed fixed point. The capped output law differs from the uncapped output law by at most $\zeta$ in TV.
\end{corollary}
The sampler checks the remaining budget before each anchor query and before each full batch of candidate queries. Appendix~\ref{app:v2-cost} proves the total variation bound by coupling the two runs with the same randomness.

\section{Error and complexity}\label{sec:local}
For a single reverse step we bound the clipping bias with exact scores and the change in the transition law caused by score estimation. Summing the squared Hellinger errors along the true reverse chain shows how the exponential decay of the clipping bias determines the grid spacing for a squared-logarithmic query bound.

\subsection{Why the clipping bias is exponentially small}
For the one-step analysis, rescale space so that $\lambda=1$ and write
\[
 \tau=1+\eta=(1-s)^{-1},\qquad v=s,\qquad S=\nabla\log p_1.
\]
\[
 m(x)=\E[U\mid U+Z=x],\qquad C(x)=\Cov(U\mid U+Z=x).
\]
Even when $\mu$ is atomic, Gaussian convolution yields a smooth, strictly positive density. Differentiating the convolution gives the following identities for the score and the Hessian of the log density in terms of the posterior mean and covariance.
\begin{equation}\label{eq:posterioridentity}
 m(x)=x+S(x),\qquad \nabla m(x)=C(x)\succeq0,\qquad
 \nabla^2\log p_1(x)=C(x)-I.
\end{equation}

Fix $y$ and define
\[
 q_{0,y}=\N(y,\gamma sI),\quad h_y=\log\rho_y-\log q_{0,y},\quad
 c_y=S(y),\quad q_y=\N(y+\gamma sc_y,\gamma sI).
\]
Substituting \eqref{eq:posterioridentity} into the Hessian of the log density ratio gives
\begin{equation}\label{eq:hessian}
 \nabla^2 h_y(x)=C(x)-\ell I,\qquad \ell=\frac{\alpha}{\gamma s}=\frac1{(d+1)s}.
\end{equation}
For $r=x-y$ set
\[
 W_y(x,t)=\langle r,\nabla h_y(y+tr)-\nabla h_y(y)\rangle,
 \quad A(x)=\ell\|r\|^2,
 \quad w_y(x,t)=\Clip_{[-tA(x),0]}W_y(x,t).
\]
Since $C\succeq0$ implies $W_y(x,t)\ge-tA(x)$, only the upper clipping threshold can change the exact-score correction. For the unguarded exact-score kernel $\overline K_y$, the Poisson generating function gives
\[
 \overline K_y(dx)\propto q_y(x)\exp\left(\int_0^1 w_y(x,t)dt\right)dx.
\]
Writing the integral of the positive part removed by clipping as
\[
 \beta_y(x)=\int_0^1[W_y(x,t)]_+dt,
\]
we apply the fundamental theorem of calculus and absorb the linear term into $q_y$ to obtain
\begin{equation}\label{eq:tilt}
 \overline K_y(dx)=\frac{e^{-\beta_y(x)}\rho_y(dx)}{\E_{\rho_y}e^{-\beta_y}},
 \qquad \TV(\rho_y,\overline K_y)\le\E_{\rho_y}\beta_y.
\end{equation}

The bound on $\beta_y$ depends on the tail of the posterior curvature in the direction of the displacement. For a fixed unit vector $e$, conditional Jensen's inequality gives $\E\exp\{e^TC(X)e/4\}\le\sqrt2$ when $X\sim p_1$ (Lemma~\ref{lem:direction}). The difficulty is that in the true reverse pair $X=U+Z$, $Y=X+\sqrt\eta Z'$, the displacement and the point where we evaluate the curvature are generally dependent, even though the standard Gaussian vectors $Z,Z'$ are independent of each other and of $U$. Lemma~\ref{lem:decouple} lets us apply the fixed-direction bound under a reference law that makes the displacement independent of the interpolation point. For sufficiently small relative steps, the likelihood ratio has bounded second moment.

\begin{proposition}[Directional clipping bias]\label{prop:bias}
For $0<s\le1/(256d)$,
\begin{equation}\label{eq:bias}
 \E_{Y\sim p_\tau}\Hel^2(\rho_Y,\overline K_Y)
 \le\E\beta_Y(X)
 \le16ds\exp\left(-\frac1{16ds}\right).
\end{equation}
\end{proposition}

The negative term in the Hessian sets the curvature threshold for clipping at $\ell=1/((d+1)s)$. A smaller relative step raises the threshold, which accounts for the scale of the exponent. Appendix~\ref{app:v2-analysis-bias} derives the exponential tilt and proves the directional bound.

\subsection{Transferring the learned score error}\label{sec:query}\label{sec:stability}
Write $e=\widehat S-S$. The oracle bound controls $\E_{p_1}\|e\|^2$, whereas the acceptance test depends on $e$ along the proposal segment. To relate the two, use the exact score to construct the reference path
\begin{equation}\label{eq:querypair}
 Y=U+\sqrt\tau N,\quad
 X^q=Y+\gamma sS(Y)+\sqrt{\gamma s}\,G,\quad
 H=X^q-Y,\quad V_t=Y+tH,
\end{equation}
where $N,G$ are independent standard Gaussian vectors, both independent of $U$. Put $A=\alpha\|G+\sqrt{\gamma s}S(Y)\|^2=\ell\|H\|^2$ and define the core event $\mathcal C=\{s\|S(Y)\|^2\le1\}$.

For $s\le c_0/d$, Lemma~\ref{lem:query} bounds the squared directional error after clipping by
\[
 \E\!\left[\ind_{\mathcal C}\min\{A^2,|\langle H,e(V_t)\rangle|^2\}\right]
 \le Cs\E_{p_1}\|e\|^2+Ce^{Cd-c/s},\qquad 0\le t\le1.
\]
The same bound holds with $e(Y)$ in place of $e(V_t)$. We rotate the Gaussian variables and change measure so that the query point has law $p_1$ and is independent of one Gaussian direction. Integrating over that direction recovers the score risk directly and avoids the factor of $d$ that would arise from bounding the inner product by the product of the norms. Where the likelihood ratio is large, we use the clipping bound. Appendix~\ref{app:v2-analysis-query} gives the rotation argument and proves Lemma~\ref{lem:query} with explicit constants.

Replacing the exact score by its estimate can also shift the Gaussian proposal mean. The unnormalized densities of accepted proposals are $q_ya$ and $\widehat q_y\widehat a$, where $a$ and $\widehat a$ are the respective acceptance probabilities. The comparison of square roots leading to \eqref{eq:unnormalized} separates the effect of the mean shift from that of the change in acceptance probability. On $\mathcal C$ the exact-score normalizing constant has a universal positive lower bound. The anchor estimates control the error on the complementary event and on the guard branch. Appendix~\ref{app:v2-analysis-stability} combines the estimates to prove the following proposition.

\begin{proposition}\label{prop:stability}
For $s\le c_0/d$,
\begin{equation}\label{eq:stability}
 \E_{Y\sim p_\tau}\Hel^2(\overline K_Y,\widehat K_{1,\eta}(Y,\cdot))
 \le Cs\E_{p_1}\|e\|^2+C e^{Cd-c/s}.
\end{equation}
\end{proposition}

We combine Propositions~\ref{prop:bias} and~\ref{prop:stability}, then rescale space by $\sqrt\lambda$ to obtain Lemma~\ref{thm:local}. The score term becomes $v\varepsilon_\lambda^2$, where $v=\lambda\eta/(\lambda+\eta)\le\eta$, so each squared score error can be weighted by the corresponding variance increment.

\subsection{Accumulating errors along the reverse chain}\label{sec:global}
Choose $0<\lambda_0<\cdots<\lambda_K$ and put
\[
 \eta_k=\lambda_{k+1}-\lambda_k,\quad
 s_k=\frac{\eta_k}{\lambda_{k+1}},\quad
 v_k=\lambda_ks_k,\qquad k=0,\ldots,K-1.
\]
Let $q_K$ be any initial law on $\R^d$ and fix $0<\zeta<1$. For $0\le k<K$,suppose $\widehat S_{\lambda_k}$ satisfies \eqref{eq:scoreerror} with error $\varepsilon_k$. Starting from $q_K$, run Algorithm~\ref{alg:kernel} in decreasing order of noise variance with the query budget \eqref{eq:budget}.

The one-sided Hellinger inequality for path measures in~\cite[Lemma C.1]{chen2024} averages each local error under the true reverse marginal, as required by the one-step estimates. We can therefore sum the weighted squared score errors before taking the square root. 
\begin{theorem}[Global error]\label{thm:global}
Assume $s_k\le c_0/d$. The law $\widehat p_0$ returned by the budgeted sampler satisfies
\begin{equation}\label{eq:global}
 \TV(\widehat p_0,p_{\lambda_0})
 \le\TV(q_K,p_{\lambda_K})+\zeta
 +C\left(\sum_{k=0}^{K-1}v_k\varepsilon_k^2
 +\sum_{k=0}^{K-1}\exp\left(-\frac{c}{ds_k}\right)\right)^{1/2}.
\end{equation}
The number of score-vector queries is deterministically at most $B_{K,\zeta}=O(K+\log(1/\zeta))$. In particular, the score-error contribution is bounded by $C(\sum_k\eta_k\varepsilon_k^2)^{1/2}$.
\end{theorem}
\begin{proof}
For each $k$, let $\rho_{k,y}$ be the law $\rho_y$ in Section~\ref{sec:algorithm} with $(\lambda,\eta)=(\lambda_k,\eta_k)$. Start both chains from $p_{\lambda_K}$ and let $P$ and $Q$ denote the path laws of the true reverse chain and the uncapped sampler, respectively. By~\cite[Lemma~C.1]{chen2024},
\begin{equation}\label{eq:chain}
 \Hel^2(P,Q)\le 7\sum_{k=0}^{K-1}
 \E_{Y\sim p_{\lambda_{k+1}}}
 \Hel^2\bigl(\rho_{k,Y},
 \widehat K_{\lambda_k,\eta_k}(Y,\cdot)\bigr).
\end{equation}

Each expectation in \eqref{eq:chain} is taken under the true marginal $p_{\lambda_{k+1}}$, so Lemma~\ref{thm:local} applies term by term. Passing to the final marginal cannot increase Hellinger distance, and $\TV\le\sqrt{2\Hel^2}$ converts the resulting bound to total variation.

Markov kernels contract total variation, so replacing $p_{\lambda_K}$ by $q_K$ at initialization changes the uncapped output law by at most $\TV(q_K,p_{\lambda_K})$. Corollary~\ref{cor:cap} bounds the additional change due to the query cap by $\zeta$ in total variation. The bound on the contribution of the score errors follows from $v_k=\lambda_k\eta_k/(\lambda_k+\eta_k)\le\eta_k$.
\end{proof}

\subsection{Choosing the grid: the two logarithmic factors}
For the endpoints in \eqref{eq:common-schedule}, a Gaussian coupling gives the smoothing bound $\BL(\mu,p_a)\le\sqrt{ad}=\delta/8$, while the Gaussian translation estimate yields the initialization bound $\TV(p_T,\N(0,TI_d))\le M_2/(2\sqrt T)\le\delta/16$.

Write $R=\log(T/a)$, so $R$ is of order $L$. On a geometric grid the relative step is constant at $s=1-e^{-R/K}\le R/K$, so the exponential terms in Theorem~\ref{thm:global} sum to at most $K\exp[-cK/(dR)]$. It follows that
\[
 K\asymp dL^2
 \quad\Longrightarrow\quad
 s\lesssim\frac1{dL},\qquad
 K\exp\!\left(-\frac{c}{ds}\right)\lesssim\delta^2
\]
for a sufficiently large implied constant in $K$. The square root of the sum is therefore $O(\delta)$. One factor of $L$ comes from the logarithmic range of noise variances and the other from the step size needed to control the accumulated clipping bias. By Corollary~\ref{cor:cap}, the $K$ steps require $O(K+\log(1/\delta))$ queries, including those spent on rejected proposals.

When a cover of the support is available, Lemmas~\ref{lem:cover} and~\ref{lem:sphere} give a finer curvature estimate. In normalized coordinates, for a uniformly random direction $E$,
\[
 \|E^TC(X)E\|_{L^p}\le128\frac{p(D_1+p)}{d+p}=:M_p,\qquad p\in\mathbb N,\ p\ge2.
\]
Here $X\sim p_1$, with $E$ independent of $X$. Rescaling the step at variance $\lambda_k$ to unit variance gives $D_1=D_{\lambda_k}(\mu)\le D_*$. For an integer $p$ of order $L$ and a sufficiently small relative step, the condition $\ell\ge4M_p$ bounds the clipping error by $4\cdot 2^{-p}$ (Proposition~\ref{prop:moment-bias}). For the refined grid, we apply \eqref{eq:chain} with separate bounds on the clipping bias and the stability error. $\ell\ge4M_p$ controls the clipping bias, and $d-1/(256s)\le-2p$ bounds the exponential term in \eqref{eq:clipped-stability} by $e^{-2p}$.
Both conditions are satisfied by choosing
\[
 \frac1s\asymp F:=d+L\min\{d,D_*+L\},\qquad
 K\asymp FL=dL+\min\{d,D_*+L\}L^2,
\]
with a sufficiently large implied constant in $K$.
The proof of Theorem~\ref{cor:accuracy} in Appendix~\ref{app:v2-analysis-schedule} specifies the constants and combines the endpoint errors with the contributions from score estimation, clipping and the query cap.

Under \eqref{eq:cov-extra}, the exact-score correction is nonpositive whenever $s\le 1/(d+1)$, so clipping introduces no bias on the grid of Corollary~\ref{cor:structured}, which requires $O((d+L)L)$ queries.

\section{Gaussian lifting on an affine support}\label{sec:exact}
For data supported on an affine space, the transverse Gaussian noise is independent of the smoothed intrinsic coordinates. This independence lets us construct a latent oracle whose mean-square error, averaged over the transverse noise, is at most the ambient error. Suppose $\mu$ is supported on the known affine subspace
\[
 E=b_0+\operatorname{im}V,\quad V^TV=\bfI_r,\quad V^Tb_0=0,
 \qquad 1\le r\le d.
\]
Choose the columns of $W$ to form an orthonormal basis of $(\operatorname{im}V)^\perp$. Write $U=b_0+VZ$ with $Z\sim\nu$ and set $\nu_\lambda=\nu*\N(0,\lambda \bfI_r)$. The score decomposition for affine supports, also used in \cite[Lemma 1]{chen2023}, gives
\begin{equation}\label{exact:eq:factor}
 p_\lambda(b_0+Vz+Ww)=\nu_\lambda(z)\varphi_\lambda^{d-r}(w),\qquad
 V^TS_\lambda(b_0+Vz+Ww)=\nabla\log\nu_\lambda(z).
\end{equation}

When $r<d$, querying the estimated score only on $E$ gives no control over the latent error. Since $E$ has zero $p_\lambda$ measure, we can alter the estimate arbitrarily on the subspace without changing its $L^2(p_\lambda)$ error. We therefore add Gaussian noise in the orthogonal directions so that averaging over the transverse noise and $z\sim\nu_\lambda$ recovers the ambient law by \eqref{exact:eq:factor}.

\begin{lemma}\label{exact:lem:lift}
Fix a finite set of noise levels. Draw $G\sim\N(0,\bfI_{d-r})$ independently of the sampling randomness, once per output trajectory, and freeze it throughout that trajectory. Define
\begin{equation}\label{exact:eq:lift}
 \widehat s_\lambda^G(z)
 =V^T\widehat S_\lambda(b_0+Vz+\sqrt\lambda WG).
\end{equation}
For almost every $G$, these are finite-valued Borel latent score fields with finite errors
\[
 \varepsilon_{\lambda,G}^2
 :=\int\|\widehat s_\lambda^G(z)-\nabla\log\nu_\lambda(z)\|^2\nu_\lambda(z)dz.
\]
They satisfy, jointly at the chosen levels,
\begin{equation}\label{exact:eq:lift-risk}
 \E_G\varepsilon_{\lambda,G}^2\le\varepsilon_\lambda^2.
\end{equation}
One evaluation of \eqref{exact:eq:lift} uses one ambient score-vector query.
\end{lemma}
\begin{proof}
For fixed $G$, the latent field is Borel by composition. Writing $e_\lambda=\widehat S_\lambda-S_\lambda$ and using the factorization in \eqref{exact:eq:factor}, we apply Tonelli's theorem and the contraction property of orthogonal projection to obtain
\begin{align*}
 \E_G\varepsilon_{\lambda,G}^2
 &=\int\int\|V^Te_\lambda(b_0+Vz+\sqrt\lambda Wg)\|^2
       \nu_\lambda(z)\varphi_1^{d-r}(g)\,dg\,dz\\
 &=\int\|V^Te_\lambda(x)\|^2p_\lambda(x)dx
 \le\int\|e_\lambda(x)\|^2p_\lambda(x)dx.
\end{align*}
The error at each level has finite expectation, hence is finite almost surely. Since the grid is finite, the same holds simultaneously at all queried levels. Each evaluation of the latent field costs one ambient query.
\end{proof}

The bound in \eqref{exact:eq:lift-risk} averages over the Gaussian seed, so we first apply the sampling theorem conditionally on the seed and then average the resulting bound.

\begin{proof}[Proof of Theorem~\ref{exact:cor:rank-rate}]
Condition on the Gaussian seed $G$. Lemma~\ref{exact:lem:lift} gives finite risk at every queried level for almost every $G$, so we can apply Theorem~\ref{cor:accuracy} in dimension $r$ with $a=\delta^2/(64r)$, $T=64(1+M_2^2)/\delta^2$ and $K=\lceil C_*rL_r^2\rceil$. To average over $G$, we first use convexity of BL to bound the error by the average conditional error. We then apply Jensen's inequality and \eqref{exact:eq:lift-risk} to bound the square root of the score energy. The affine isometry preserves Lipschitz constants, and the query cap holds for every $G$.

For the refined bound, apply Theorem~\ref{cor:accuracy} to $\nu$ conditionally on $G$, now taking $K=\lceil C_*[r+L_r\min\{r,D_*^\nu+L_r\}]L_r\rceil$. The local bias depends only on $\nu$, with $D_{\lambda_k}(\nu)\le D_a(\nu)\le D_*^\nu$. Averaging over the seed leaves the oracle error bound and the refined query cap unchanged.
\end{proof}

By \eqref{exact:eq:factor}, one transverse Gaussian draw per trajectory suffices to preserve the mean-square error bound, and each latent query costs one ambient query. 

\section{Approximate and structured affine support}\label{sec:approx}
\subsection{General projection residuals}
When the data lie near the known affine space, projection changes both the target and the law under which we evaluate the lifted score. We use the projection residual to bound the distance to the projected target, then estimate the score error under the projected reference law. For $1\le r\le d$, choose orthonormal affine coordinates so that $E=\R^r\times\{0\}$ and write $U=(Z,R)\sim\mu$, with the oracle expressed in the same coordinates. Set $\nu=\mathcal L(Z)$ and $\rho^2=\E\|R\|^2$. For $M_2^2\ge\E\|Z\|^2$ and $0<\delta<1/4$, define
\begin{equation}\label{eq:geometric-parameters}
 L=\log\frac{er(1+M_2^2)}\delta,\qquad
 a=\frac{\delta^2}{256r},\qquad
 T=\frac{256(1+M_2^2)}{\delta^2}.
\end{equation}
We assume that the oracle is available throughout $[a,T]$ and that $\mathcal E_{a,T}<\infty$. Access to the full interval lets us randomize the phase of the noise grid so that the integrated risk bounds the expected weighted error on the grid.

\begin{theorem}[General projection residuals]\label{sub:thm:main}
Suppose $\E\|U\|^2<\infty$ and the rank-$r$ affine space and moment bound above are supplied. There is a clipped-lift implementation of Algorithm~\ref{alg:kernel}, using one Gaussian seed and one random noise-grid phase per trajectory, whose output lies in $E$ and satisfies
\begin{align}
 \BL(\mathcal L(\widehat U),\mu)
 &\le\delta+\rho+C\sqrt{\mathcal E_{a,T}}
       +C\frac\rho\delta\sqrt{r(r+L)},\label{sub:eq:main-error}\\
 N_{\mathrm{queries}}&\le CrL^2
 \quad\text{deterministically}.\label{sub:eq:main-cost}
\end{align}
\end{theorem}
In particular, $\rho\lesssim\delta^2/\sqrt{r(r+L)}$ and $\mathcal E_{a,T}\lesssim\delta^2$ suffice for $O(\delta)$ error. The proof uses score clipping and entropy dissipation along the heat flow (Appendix~\ref{app:v2-approx}). With exact ambient scores, Corollary~\ref{cor:exact-geometric} reduces the geometric term to $C\rho\sqrt r/\delta$ at the same query cost.

\paragraph{Why the bound has these terms.}
The projection costs at most $\rho$ by the coupling of $(Z,R)$ and $(Z,0)$. To sample from the projected law, we again add transverse Gaussian noise to the query points, which gives the reference law
\[
 q_\lambda=\mathcal L(Z,0)*\N(0,\lambda \bfI_d)
          =\nu_\lambda\otimes\N(0,\lambda \bfI_{d-r}).
\]
Even with exact ambient scores, the discrepancy from the reference score can persist. Writing $J_q(\lambda)$ for the mean squared discrepancy in the retained coordinates under $q_\lambda$, we obtain
\[
 \KL(q_a\|p_a)\le\frac{\rho^2}{2a},\qquad
 \int_a^T J_q(\lambda)\,d\lambda\le\frac{\rho^2}{a}.
\]
The first bound follows by comparing Gaussian observations centered at $(Z,0)$ and $(Z,R)$. For the second, we use relative entropy dissipation along the heat flow and an approximation argument (Lemma~\ref{sub:lem:heat}).

To transfer the estimation error from $p_\lambda$ to $q_\lambda$, we clip the lifted score to a ball of radius $M/\sqrt\lambda$, choosing $M^2$ of order $r+L$. Projecting both the estimated and the exact score onto the ball bounds the norm of their difference, allowing us to compare the risks via Hellinger distance. By Lemma~\ref{sub:lem:clip}, the extra integrated squared error is at most a constant times $(r+L)\rho^2/a$ plus an exponentially small clipping remainder. Taking the square root gives the last term in \eqref{sub:eq:main-error}.

To relate the integrated error to the finite grid, take $h=\log(T/a)/K\le\log2$ and draw a phase $\Theta\sim\operatorname{Unif}[0,1]$ independently of the Gaussian seed. We fix both draws for the entire trajectory. For any nonnegative measurable error profile $F$, Lemma~\ref{sub:lem:grid} gives
\[
 \E_\Theta\sum_k\eta_kF(\lambda_k)
 \le2\int_a^T F(\lambda)\,d\lambda.
\]
We thus apply the sampling theorem in dimension $r$ conditionally on the seed and phase, then average the resulting bound. Appendix~\ref{app:v2-approx} gives the construction and endpoint estimates, including the sharper bound for exact scores.

\subsection{Conditional centering and contamination}\label{sec:strongsub}
The general bound uses only the second moment of the residual. If $\E[R\mid Z]=0$, the linear term in the expansion of the conditional second moment of the likelihood ratio vanishes. Zero cross-covariance alone does not imply conditional centering. When the conditionally centered residual is also bounded, the entropy bound depends on a fourth-order quantity involving the conditional covariance. Write
\[
 \Sigma(Z)=\E[RR^T\mid Z],\qquad
 V_4=\E\tr(\Sigma(Z)^2).
\]
\begin{theorem}[Conditionally centered residuals]\label{cor:centered-rate}
Under the assumptions of Theorem~\ref{sub:thm:main}, suppose additionally that $\E[R\mid Z]=0$ and $\|R\|\le b$ almost surely, with $b^2\le a$. A raw Gaussian lift yields an output law $Q$ on $E$ satisfying
\begin{align}
 \BL(Q,\mu)&\le\delta+\rho+C\sqrt{\mathcal E_{a,T}}
          +C\frac{r\sqrt{V_4}}{\delta^2},\label{eq:centered-final}\\
 N_{\mathrm{queries}}&\le CrL^2\quad\text{deterministically}.\nonumber
\end{align}
Consequently, $b\le c\delta^{3/2}/\sqrt r$ and $\mathcal E_{a,T}\le c\delta^2$ give $O(\delta)$ error for a sufficiently small universal $c$.
\end{theorem}

For a mixture with a small contaminating component, we take the clean component on the affine space as the reference. Since the mixture dominates the clean component up to a constant, we can transfer the score error regardless of how far the contaminated points lie from the subspace.

\begin{theorem}[Small-mass contamination]\label{thm:contamination}
Let $\mu=(1-\pi)\nu_E+\pi\chi$, where $0\le\pi<1$, $1\le r\le d$, $\nu_E$ is supported on a supplied rank-$r$ affine space, and $\chi$ has finite second moment. Let $M_2^2$ bound the second moment of the intrinsic coordinates of $\nu_E$, and define $a,T,L$ by \eqref{eq:geometric-parameters}. Under the interval-oracle assumption for the contaminated law $\mu$, a raw-lift sampler returns $Q$ on $E$ with
\begin{align}
 \BL(Q,\mu)&\le\delta+2\pi
 +C\left[\frac{\mathcal E_{a,T}}{1-\pi}-\log(1-\pi)\right]^{1/2},\label{eq:contamination}\\
 N_{\mathrm{queries}}&\le CrL^2\quad\text{deterministically}.\nonumber
\end{align}
\end{theorem}
For $\pi\le1/2$, the bound reduces to $O(\delta+\sqrt{\mathcal E_{a,T}}+\sqrt\pi)$. In both models the smoothed ambient law dominates the smoothed reference law up to a constant. For bounded, conditionally centered residuals with
$b^2\le a$, Lemma~\ref{thm:centered} bounds
$\KL(q_a\|p_a)$ by $CV_4/a^2$ in place of
$\rho^2/(2a)$. For contamination we take $q_\lambda=\nu_E*\N(0,\lambda \bfI_d)$, so the mixture representation gives
\[
 q_\lambda\le(1-\pi)^{-1}p_\lambda,
 \qquad \KL(q_a\|p_a)\le-\log(1-\pi).
\]
In either case, domination lets us transfer the estimation error without clipping the score, while the entropy bound controls the geometric discrepancy. Appendix~\ref{app:v2-structured} proves the transfer bound and applies it to both models.

\section{Conclusion}

In this work, we have studied the sampling problem based on the estimates of the scores of Gaussian-smoothed data distributions and obtained a sharp query bound. 
One factor of $L$ in the $O(dL^2)$ query bound comes from the range of noise levels, $\log(T/a)\asymp L$, and the other from controlling the accumulated clipping bias. Because the one-step bias decays exponentially in $1/(ds)$, a relative step $s$ of order $1/(dL)$ suffices over the entire reverse chain.

Although the sampler queries the score along proposal segments, we can bound the effect of score estimation using only the mean-square error under $p_\lambda$. A change of measure lets us average the squared inner product of the score error with an independent Gaussian vector, avoiding an extra factor of $d$ in the weighted sum. For fixed $d$ and $M_2$, the sampler thus achieves $O(\delta)$ error in the bounded-Lipschitz distance with $O(\log^2(1/\delta))$ queries
whenever $\sum_k\eta_k\varepsilon_{\lambda_k}^2=O(\delta^2)$.

If the target is supported on a known $r$-dimensional affine subspace, the sampler needs only $O(rL_r^2)$ ambient score queries. We draw one Gaussian vector in the orthogonal complement per trajectory and recover
the ambient mean-square error bound by averaging over that draw. When the data are near the subspace, the distance moved by the projection accounts for only part of the error, since the projection can change the score even in the retained coordinates.

\clearpage
\appendix
\section{Query-count estimates}\label{app:v2-cost}

\begin{proof}[Proof of Lemma~\ref{thm:cost}]
Fix the observation $y$ and the oracle. If $\sqrt v\|\widehat c\|>2$,
the sampler returns a Gaussian draw after one query. Otherwise the
cached vector $\widehat c=\widehat S_\lambda(y)$ determines the same
proposal law on every attempt. We first bound the probability of
acceptance, then count the marks on all attempts up to acceptance.

Write $m=\sqrt{\gamma v}\,\widehat c$, so $\|m\|^2\le4\gamma\le8$.
For $G\sim\N(0,\bfI_d)$ the proposal displacement is
$\sqrt{\gamma v}(G+m)$, whence
\[
 A=\alpha\|G+m\|^2,\qquad J\mid G\sim\Pois(A/2).
\]
We take $J=0$ when $A=0$. A proposal with no marks is always
accepted, so the probability $\widehat Z_y$ of acceptance in one attempt satisfies
\begin{align*}
 \widehat Z_y&\ge\E e^{-A/2}
  =(1+\alpha)^{-d/2}
   \exp\!\left(-\frac{\alpha\|m\|^2}{2(1+\alpha)}\right)\\
 &\ge \exp(-1/2-2\alpha)\ge e^{-5/2}=:z_0,
\end{align*}
where we used $d\alpha=1$ and $\gamma=1+\alpha$.
For $0<\theta<\log 2$, put $u=e^\theta-1$. Conditioning on $G$
and completing the square gives
\[
 M(\theta):=\E e^{\theta J}
 =\E e^{uA/2}
 =(1-\alpha u)^{-d/2}
   \exp\!\left(\frac{\alpha u\|m\|^2}{2(1-\alpha u)}\right).
\]
Since $-\log(1-x)\le x/(1-x)$ for $0\le x<1$,
$\log M(\theta)\le 9u/[2(1-u)]$. At $\theta_0=1/128$ we have
$u\le1/127$, so $\Delta:=M(\theta_0)-1\le e^{1/28}-1<z_0/2$.

The acceptance test uses the marks whose number we are counting.
Let $\mathcal A$ be the acceptance event for one attempt. With $\ind_B$ denoting the indicator of an event $B$, write
\[
 M_+=\E[e^{\theta_0J}\ind_{\mathcal A}]\le \widehat Z_y+\Delta,
 \qquad
 M_-=\E[e^{\theta_0J}\ind_{\mathcal A^c}]
       \le1-\widehat Z_y+\Delta<1.
\]
With $y$ fixed, successive attempts are independent and have the same
law. Since $\widehat Z_y\ge z_0$, the sampler terminates almost surely.
Summing over the number of rejections before acceptance gives
\[
 \E e^{\theta_0(N_y-1)}
  =\sum_{n=0}^\infty M_-^nM_+
  =\frac{M_+}{1-M_-}
  \le\frac{\widehat Z_y+\Delta}{\widehat Z_y-\Delta}\le3.
\]
The anchor query contributes the factor $e^{\theta_0}$, proving
\eqref{eq:costmgf}. Attempt $n+1$ is reached with probability
$(1-\widehat Z_y)^n$, independently of its own mark count. Thus
\[
 \E N_y=1+\frac{\E J}{\widehat Z_y}
  =1+\frac{1+\alpha\|m\|^2}{2\widehat Z_y}
  \le1+\tfrac92 e^{5/2}<56.
\]
\end{proof}

\begin{proof}[Proof of Corollary~\ref{cor:cap}]
For the uncapped run, let $N^{(i)}$ be the number of queries on the
$i$th step in execution order and $\mathcal F_{i-1}$ the history just
before that step. The uniform bound in \eqref{eq:costmgf} gives
$\E[e^{\theta_0N^{(i)}}\mid\mathcal F_{i-1}]\le4$. Iterated conditioning
and Markov's inequality yield
\[
 \E e^{\theta_0N_{\mathrm{tot}}}\le4^K,\qquad
 \Prob(N_{\mathrm{tot}}>b)\le4^K e^{-\theta_0 b},
 \qquad N_{\mathrm{tot}}=\sum_{i=1}^K N^{(i)}.
\]
Take $b=\theta_0^{-1}(K\log4+\log(1/\zeta))$. Couple the two runs
by using the same random draws until the capped run would exceed
$B_{K,\zeta}=\lceil b\rceil$. The budget is checked before the anchor
query and again before the batch of $J$ queries on each segment.
On $\{N_{\mathrm{tot}}\le B_{K,\zeta}\}$ neither check stops the run,
so the two outputs agree. Their total variation distance is at most
$\Prob(N_{\mathrm{tot}}>B_{K,\zeta})\le\zeta$.
\end{proof}

\section{Error and complexity proofs}\label{app:v2-analysis}

\subsection{Posterior identities and moment bounds}\label{app:v2-analysis-moments}

In Appendices~\ref{app:v2-analysis-moments}--\ref{app:cover-refinement} we divide space by the square root of the lower noise variance unless stated otherwise.
We use $U\sim\mu$ for the rescaled data and $\eta$ for the rescaled variance increment, so
\[
 \lambda=1,\qquad \tau=1+\eta=(1-s)^{-1},\qquad
 v=s=\frac{\eta}{1+\eta},\qquad \ell=\frac{1}{(d+1)s}.
\]
In these coordinates, $S=S_1$ and $\widehat S=\widehat S_1$.
Let $X=U+Z$ with $Z\sim\N(0,\bfI_d)$ independent of $U$. The posterior at $X=x$ has
density $\varphi_1(x-u)/p_1(x)$ with respect to $\mu(du)$.
Writing $m(x)$ and $C(x)$ for its mean and covariance, we obtain
$S(x)=\nabla\log p_1(x)=m(x)-x$ and
\[
 \partial_j m_i(x)
 =\E[U_i(U_j-x_j)\mid X=x]-m_i(x)(m_j(x)-x_j)
 =C_{ij}(x).
\]
Indeed, $\partial_j\varphi_1(x-u)=(u_j-x_j)\varphi_1(x-u)$, and on compact sets of $x$
the Gaussian factor times any polynomial in $u$ is uniformly bounded.
This justifies differentiation under the integral and proves \eqref{eq:posterioridentity}.

The anchor $Y$ has law $p_\tau$, although the score is evaluated at variance one.
To change the variance while keeping the data point fixed, write
\[
 P_b(du,dy)=\mu(du)\varphi_b(y-u)\,dy,\qquad b\in\{1,\tau\},
\]
and let $\E_b$ denote expectation under $P_b$. Thus $(U,X)$ has law $P_1$,
while $(U,Y)$ has law $P_\tau$.

\begin{lemma}\label{lem:moments}
At unit variance,
\begin{align}
 \E\exp(\|S(X)\|^2/4)&\le 2^{d/2},
 &\E\exp(\tr C(X)/4)&\le 2^{d/2},\label{eq:baseexp}\\
 \E\exp(\|m(X)-U\|^2/16)&\le 2^{d/2}.\label{eq:residualexp}
\end{align}
For $0<s\le1/64$ the anchor satisfies
\begin{equation}\label{eq:shiftedexp}
 \E\exp(\|S(Y)\|^2/8)\le \exp(d),\qquad
 \E\exp(\|m(Y)-U\|^2/64)\le \exp(d).
\end{equation}
\end{lemma}
\begin{proof}
Since $S(X)=\E[-Z\mid X]$ and $\tr C(X)\le\E[\|Z\|^2\mid X]$,
conditional Jensen's inequality bounds both moments in \eqref{eq:baseexp} by
$\E\exp(\|Z\|^2/4)=2^{d/2}$.
Using $m(X)-U=S(X)+Z$ and Cauchy--Schwarz gives
\[
 \E\exp(\|m(X)-U\|^2/16)
 \le \bigl(\E\exp(\|S(X)\|^2/4)\,\E\exp(\|Z\|^2/4)\bigr)^{1/2}.
\]
Under $P_1(du,dy)$ the difference $y-u$ is standard Gaussian, so
\begin{equation}\label{eq:anchorT}
 T_\tau(u,y)=\frac{dP_\tau}{dP_1}(u,y)
 =\tau^{-d/2}\exp\!\left(\frac{s\|y-u\|^2}{2}\right),\qquad
 \E_1 T_\tau^2
 =\tau^{-d}(1-2s)^{-d/2}
 =\left(1+\frac{s^2}{1-2s}\right)^{d/2}.
\end{equation}
The second moment is at most $\exp(ds^2)$ for $s\le1/64$, hence at most two
if $s\le1/(256d)$. For either integrand $f(u,y)$ in \eqref{eq:shiftedexp},
\eqref{eq:baseexp}--\eqref{eq:residualexp} give $\E_1 f^2\le 2^{d/2}$.
Consequently $\E_\tau f=\E_1(T_\tau f)\le2^{d/4}\exp(ds^2/2)\le\exp(d)$.
\end{proof}

\begin{lemma}\label{lem:anchor}
Let $0<s\le1/64$ and $\mathcal C=\{s\|S(Y)\|^2\le1\}$.
For any Borel field $e\colon\R^d\to\R^d$ and $B>0$,
\begin{align}
 \E_{Y\sim p_\tau}\min\{1,Bs\|e(Y)\|^2\}
 &\le B\exp(1/2)\,s\,\E_{X\sim p_1}\|e(X)\|^2
       +\exp\!\left(d-\frac1{8s}\right),\label{eq:anchorcoverage}\\
 \Prob(\mathcal C^c)&\le\exp\!\left(d-\frac1{8s}\right).\label{eq:coretail}
\end{align}
\end{lemma}
\begin{proof}
Where $\|Y-U\|^2\le1/s$, \eqref{eq:anchorT} bounds the likelihood ratio by $\exp(1/2)$.
On the complement the integrand in \eqref{eq:anchorcoverage} is at most one,
and the Gaussian tail satisfies
\[
 P_\tau\{\|Y-U\|^2>1/s\}\le 2^{d/2}\exp\!\left(-\frac{1}{4\tau s}\right)
 \le \exp\!\left(d-\frac{1}{8s}\right)
\]
because $\tau\le2$. Markov's inequality applied to \eqref{eq:shiftedexp} gives \eqref{eq:coretail}.
\end{proof}

\subsection{Directional clipping bias}\label{app:v2-analysis-bias}

Fix $y$ and use $h_y,q_{0,y},q_y$ from Section~\ref{sec:local}.
Since $\nabla h_y(y)=c_y=S(y)$, integration along the proposal segment gives
\begin{align*}
 \int_0^1 W_y(x,t)\,dt&=h_y(x)-h_y(y)-\langle c_y,x-y\rangle,\\
 \log\frac{q_y(x)}{q_{0,y}(x)}
 &=\langle c_y,x-y\rangle-\frac{\gamma s}2\|c_y\|^2 .
\end{align*}
Since $W_y(x,t)\ge -tA(x)$, clipping removes only the positive part
$[W_y(x,t)]_+$, where $[b]_+=(b)_+=\max\{b,0\}$.
The linear terms cancel, so the unguarded kernel is proportional to
$\exp(-\beta_y(x))\rho_y(dx)$ with $\beta_y(x)=\int_0^1[W_y(x,t)]_+\,dt$.
If $z_y=\E_{\rho_y}\exp(-\beta_y)$, then
$\rho_y-z_y\overline K_y$ is a nonnegative measure of mass $1-z_y$.
Thus
\[
 \TV(\rho_y,\overline K_y)\le 1-z_y
   =\E_{\rho_y}[1-\exp(-\beta_y)]\le \E_{\rho_y}\beta_y,
\]
as asserted in \eqref{eq:tilt}.

\begin{lemma}\label{lem:direction}
Let $X\sim p_1$ and let $E$ be a fixed unit vector or a random unit vector independent of $X$.
For every $b\ge0$,
\[
 \E\exp(E^TC(X)E/4)\le\sqrt2,\qquad
 \E[(E^TC(X)E-b)_+^2]\le32\sqrt2\,\exp(-b/4).
\]
\end{lemma}
\begin{proof}
For a fixed unit vector $u$, the conditional mean minimizes squared error.
Centering $\langle u,U\rangle$ at $\langle u,X\rangle$ thus gives
$u^TC(X)u\le\E[\langle u,Z\rangle^2\mid X]$. By conditional Jensen's inequality,
\[
 \E\exp(u^TC(X)u/4)\le \E\exp(\langle u,Z\rangle^2/4)=\sqrt2 .
\]
For a random direction independent of $X$, integrate this bound over its law.
Integrating the tail estimate
$\Prob(E^TC(X)E>b+w)\le\sqrt2\,\exp(-(b+w)/4)$
against $2w\,dw$ over $w>0$ gives the second inequality.
\end{proof}

For the true reverse pair let $Y=X+\sqrt\eta Z'$, where $Z'$ is standard Gaussian
and independent of $(U,Z)$. Put
\[
 \Delta=X-Y,\qquad \Xi_t=Y+t\Delta=U+Z-(1-t)\Delta .
\]
At $t<1$ the displacement enters both the point $\Xi_t$ and the direction of the
quadratic form. The next change of measure separates them.

\begin{lemma}\label{lem:decouple}
Let $\Pi_t$ be the law of $(U,\Xi_t,\Delta)$ and put
$\Pi^\circ(du,dz,dh)=\mu(du)\varphi_1(z-u)\,dz\,\varphi_\eta(h)\,dh$.
For $b=1-t$ with $0\le t\le1$ and $2b^2\eta<1$,
\[
 R_t(u,z,h)=\frac{d\Pi_t}{d\Pi^\circ}(u,z,h)
 =\exp\!\left(-b\langle h,z-u\rangle-\frac{b^2}{2}\|h\|^2\right),
 \qquad \E_{\Pi^\circ}R_t^2=(1-2b^2\eta)^{-d/2}.
\]
\end{lemma}
\begin{proof}
Since $\Delta=-\sqrt\eta Z'$ is independent of $(U,Z)$,
the conditional density of $\Xi_t$ given $(U,\Delta)=(u,h)$ is $\varphi_1(z-u+bh)$.
Dividing by $\varphi_1(z-u)$ gives $R_t$. Integrating $R_t^2$ first in $z$ under the
reference law gives $\exp(b^2\|h\|^2)$, whose Gaussian integral in $h$ yields the stated moment.
\end{proof}

\begin{proof}[Proof of Proposition~\ref{prop:bias}]
By \eqref{eq:hessian},
\[
 W_Y(X,t)=\int_0^t\Delta^T(C(\Xi_u)-\ell \bfI_d)\Delta\,du.
\]
Using $[\int f]_+\le\int[f]_+$ and exchanging the order of integration gives
\begin{equation}\label{eq:beta-direction}
 \beta_Y(X)\le\int_0^1(1-t)
           [\Delta^T(C(\Xi_t)-\ell \bfI_d)\Delta]_+\,dt .
\end{equation}
Under $\Pi^\circ$ the displacement has independent radius and direction, both independent
of the interpolation point. The radius has fourth moment $\eta^2d(d+2)$ and the direction
is uniform on the unit sphere (on the two signs for $d=1$).
Let $E$ have this uniform law independently of $X\sim p_1$.
The squared $L^2(\Pi^\circ)$ norm of the positive part in \eqref{eq:beta-direction}
is therefore $\eta^2d(d+2)\,\E[(E^TC(X)E-\ell)_+^2]$.
For $s\le1/(256d)$ we have $\eta=s/(1-s)\le2s$ and $d\eta\le1/128$.
Lemma~\ref{lem:decouple} gives
$\|R_t\|_{L^2(\Pi^\circ)}\le(1-2\eta)^{-d/4}\le\exp(d\eta)$.
Applying Cauchy--Schwarz under $\Pi^\circ$ for each $t$ and integrating $1-t$ gives
\begin{equation}\label{eq:direction-reduction}
 \E\beta_Y(X)\le
 \frac{\eta\sqrt{d(d+2)}}2\,\exp(d\eta)\,
       \big\|(E^TC(X)E-\ell)_+\big\|_{L^2}.
\end{equation}
Lemma~\ref{lem:direction} bounds the last norm by
$\sqrt{32\sqrt2}\exp(-\ell/8)$. Since $\ell=1/((d+1)s)\ge1/(2ds)$ and
$\sqrt3\exp(1/128)\sqrt{32\sqrt2}<16$, the right-hand side is at most
$16ds\exp(-1/(16ds))$.
Finally $\Hel^2\le\TV$ and \eqref{eq:tilt} bound the mean squared Hellinger error by
$\E\beta_Y(X)$.
\end{proof}

\subsection{The reference proposal path}\label{app:v2-analysis-query}

In \eqref{eq:querypair}, the displacement $H=X^q-Y$ contains the Gaussian noise $G$ that also enters $V_t=Y+tH$. A rotation of $(N,G)$ isolates the linear combination that appears in $V_t$. After a change of variables we can integrate over the remaining Gaussian vector with $V_t$ fixed.

\begin{lemma}\label{lem:query}
Let $0<s\le 1/(256d)$, $A=\ell\|H\|^2$ and $\mathcal C=\{s\|S(Y)\|^2\le1\}$. For any Borel field $e\colon\R^d\to\R^d$ and $0\le t\le1$, the exact-score proposal in \eqref{eq:querypair} satisfies
\begin{equation}\label{eq:querycoverage}
 \E\!\left[\ind_{\mathcal C}\min\{A^2,|\langle H,e(V_t)\rangle|^2\}\right]
 \le 10^4\left(s\E_{p_1}\|e\|^2+\exp\left(d-\frac1{256s}\right)\right).
\end{equation}
Taking $t=0$ gives the same estimate at the anchor $Y$.
\end{lemma}
\begin{proof}
Fix $t$ and put $D=m(Y)-U$. Since $S(Y)=D-\sqrt\tau N$, the Gaussian terms in $V_t-U$ are $(1-\gamma st)\sqrt\tau N+t\sqrt{\gamma s}\,G$. Write
\[
 \omega_t=(1-\gamma st)^2\tau+\gamma st^2,\qquad
 a_t=\frac{(1-\gamma st)\sqrt\tau}{\sqrt{\omega_t}},\qquad
 b_t=\frac{t\sqrt{\gamma s}}{\sqrt{\omega_t}}.
\]
The vectors $R=a_tN+b_tG$ and $O=-b_tN+a_tG$ are independent standard Gaussians, independent of $U$, because $a_t^2+b_t^2=1$. In these coordinates,
\begin{equation}\label{eq:queryrotation}
 V_t=U+\sqrt{\omega_t}R+\gamma stD,\qquad
 Y=U+\sqrt\tau(a_tR-b_tO),\qquad G=b_tR+a_tO.
\end{equation}
Expanding $\omega_t$ gives
\[
 \omega_t-1=\frac{s}{1-s}
 \bigl[1-\gamma+\gamma(1-t)^2+\gamma(\gamma-1)st^2\bigr].
\]
Since $1\le\gamma\le2$, we have $|1-\gamma+\gamma(1-t)^2|\le1$ and $0\le\gamma(\gamma-1)st^2\le2s$. Thus $|\omega_t-1|\le4s$, $b_t^2\le3s$ and $a_t>0$.

Let $\mathsf P_t$ denote the law of $(U,V_t,O)$ in \eqref{eq:queryrotation}. To compare it with
\[
 \mathsf Q(du,dz,do)=\mu(du)\varphi_1(z-u)\,dz\,\varphi_1(o)\,do,
\]
fix $U=u$ and $O=o$, and change variables from $R=r$ to $V_t=F_{u,o}(r)$. With $y=u+\sqrt\tau(a_tr-b_to)$, the map and its derivative are
\[
 F_{u,o}(r)=u+\sqrt{\omega_t}r+\gamma st[m(y)-u],\qquad
 DF_{u,o}(r)=\sqrt{\omega_t}\bfI_d+\gamma st\sqrt\tau a_t C(y).
\]
By \eqref{eq:posterioridentity}, $DF_{u,o}\succeq\sqrt{\omega_t}\bfI_d$. For $h=r-r'$,
\[
 \langle F_{u,o}(r)-F_{u,o}(r'),h\rangle
 =\int_0^1 h^\top DF_{u,o}(r'+wh)h\,dw
 \ge\sqrt{\omega_t}\|h\|^2 .
\]
Cauchy--Schwarz gives $\|F_{u,o}(r)-F_{u,o}(r')\|\ge\sqrt{\omega_t}\|r-r'\|$,
so the map is injective and has closed image. The image is open by the inverse function theorem and hence equals $\R^d$. The implicit function theorem gives smooth dependence of the inverse on $(u,z,o)$. We can therefore change variables at each $(u,o)$ and integrate against $\mu(du)\varphi_1(o)\,do$, even for singular $\mu$.

At $r=F_{u,o}^{-1}(z)$ the likelihood ratio is
\[
 \Lambda_t(u,z,o)=\frac{d\mathsf P_t}{d\mathsf Q}(u,z,o)
 =\frac{\varphi_1(r)}{\varphi_1(z-u)\det DF_{u,o}(r)}.
\]
Recovering $R,Y,D$ from $(U,V_t,O)$ by the inverse map, we obtain
\begin{align*}
 \log\Lambda_t
 &\le -\tfrac d2\log\omega_t+\tfrac12(\omega_t-1)\|R\|^2
 +\sqrt{\omega_t}\gamma st\langle R,D\rangle
 +\tfrac12\gamma^2s^2t^2\|D\|^2\\
 &\le4s(d+\|R\|^2+\|D\|^2).
\end{align*}
Indeed, $-\tfrac12\log\omega_t\le3s$ and the mixed term is at most $2s(\|R\|^2+\|D\|^2)$. On $\mathcal G_t=\{s(\|R\|^2+\|D\|^2)\le1\}$ we thus have $\Lambda_t\le\exp(5)$.

On $\mathcal C\cap\mathcal G_t$, the representation $H=\gamma sS(Y)+\sqrt{\gamma s}(b_tR+a_tO)$ gives, for every $w\in\R^d$,
\begin{align*}
 |\langle H,w\rangle|^2
 &\le 3\bigl(\gamma^2s^2\|S(Y)\|^2+\gamma s b_t^2\|R\|^2\bigr)\|w\|^2
      +3\gamma s a_t^2|\langle O,w\rangle|^2\\
 &\le 30s\bigl(\|w\|^2+|\langle O,w\rangle|^2\bigr).
\end{align*}
Take $w=e(V_t)$, change measure to $\mathsf Q$ and drop the indicator on the right. Under $\mathsf Q$, $V_t\sim p_1$ and $O$ is independent of $V_t$, so
\[
 \E_{\mathsf Q}\!\left[|\langle O,e(V_t)\rangle|^2\mid V_t\right]=\|e(V_t)\|^2.
\]
Consequently,
\[
 \E_{\mathsf P_t}\!\left[\ind_{\mathcal C\cap\mathcal G_t}|\langle H,e(V_t)\rangle|^2\right]
 \le60\exp(5)\,s\E_{p_1}\|e\|^2.
\]

On $\mathcal G_t^c$ we use the cutoff $A^2$. Under the proposal law, either $\|R\|^2$ or $\|D\|^2$ exceeds $1/(2s)$ on this event. The Gaussian moment $\E\exp(\|R\|^2/4)=2^{d/2}$ and \eqref{eq:shiftedexp} give
$\Prob(\mathcal G_t^c)\le2\exp(d-1/(128s))$.
On $\mathcal C$, the shift in $A=d^{-1}\|G+\sqrt{\gamma s}S(Y)\|^2$ has squared norm at most $2$. Hence
\[
 \E[\ind_{\mathcal C} A^4]
 \le \frac{128}{d^4}\bigl(d(d+2)(d+4)(d+6)+16\bigr)
 \le 2\cdot10^4,
\]
where the product is the eighth moment of $\|G\|$. Cauchy--Schwarz bounds
$\E[\ind_{\mathcal C\cap\mathcal G_t^c} A^2]$ by $200\exp(d/2-1/(256s))$.
Combining the two events proves \eqref{eq:querycoverage}, since $60\exp(5)<10^4$.
\end{proof}

\subsection{Stability under score estimation}\label{app:v2-analysis-stability}

We keep the score error separate from the clipping bias. The covering argument in Appendix~\ref{app:cover-refinement} will replace only the bias estimate. The two estimates below prove Proposition~\ref{prop:stability} and Lemma~\ref{thm:local}, respectively.

\begin{proposition}\label{prop:explicit-local}
At $\lambda=1$, for $0<s\le1/(256d)$,
\begin{equation}\label{eq:clipped-stability}
 \E_{Y\sim p_\tau}\Hel^2(\overline K_Y,\widehat K_{1,\eta}(Y,\cdot))
 \le 2\cdot10^5\left(s\varepsilon_1^2+\exp\left(d-\frac1{256s}\right)\right).
\end{equation}
For every $\lambda>0$ and $0<s\le1/(512d)$,
\begin{equation}\label{eq:explicit-local}
 \E_{Y\sim p_{\lambda+\eta}}\Hel^2(\rho_Y,\widehat K_{\lambda,\eta}(Y,\cdot))
 \le10^6\left(v\varepsilon_\lambda^2+\exp\left(-\frac1{512ds}\right)\right).
\end{equation}
\end{proposition}
\begin{proof}
Work first at $\lambda=1$ and write $e=\widehat S_1-S$, $\widehat K_y=\widehat K_{1,\eta}(y,\cdot)$ and
\[
 B_s=s\varepsilon_1^2+\exp\left(d-\frac1{256s}\right).
\]
On $\mathcal C$, the guard condition $\sqrt s\|\widehat S_1(Y)\|>2$ implies $\sqrt s\|e(Y)\|>1$. Since $\Hel^2\le1$, the contribution from the guard on $\mathcal C$ and from all of $\mathcal C^c$ is bounded by
\[
 \E_{p_\tau}\min\{1,s\|e(Y)\|^2\}+\Prob(\mathcal C^c)\le 3B_s
\]
by \eqref{eq:anchorcoverage} and \eqref{eq:coretail}.

For each $y$, define the acceptance probabilities on the proposal branch by
\[
 a_y(x)=\exp\left(\int_0^1 w_y(x,t)\,dt\right),\qquad
 \widehat a_y(x)=\exp\left(\int_0^1\widehat w_y(x,t)\,dt\right).
\]
When $s\|S(y)\|^2\le1$ and the guard condition fails, $\overline K_y$ and $\widehat K_y$ have densities proportional to $q_ya_y$ and $\widehat q_y\widehat a_y$, respectively. Both acceptance probabilities lie in $[\exp(-A(x)/2),1]$. Integrating the lower bound against $q_y=\N(y+\gamma sS(y),\gamma s \bfI_d)$ gives
\[
 Z_y:=\E_{q_y}a_y
 \ge(1+\alpha)^{-d/2}
 \exp\left(-\frac{\alpha\gamma s\|S(y)\|^2}{2(1+\alpha)}\right)
 \ge\exp(-1),
\]
because $d\alpha=1$, $\gamma=1+\alpha$ and $s\|S(y)\|^2\le1$.
For $f=\sqrt{q_ya_y}$ and $g=\sqrt{\widehat q_y\widehat a_y}$, the reverse triangle inequality gives
\[
 \left\|\frac{f}{\|f\|_2}-\frac{g}{\|g\|_2}\right\|_2
 \le\frac{2\|f-g\|_2}{\|f\|_2}.
\]
Splitting $f-g$ at $\sqrt{q_y\widehat a_y}$ and using $\widehat a_y\le1$ yields
\begin{equation}\label{eq:unnormalized}
 \Hel^2(\overline K_y,\widehat K_y)
 \le \frac8{Z_y}\Hel^2(q_y,\widehat q_y)
      +\frac4{Z_y}\E_{q_y}(\sqrt{a_y}-\sqrt{\widehat a_y})^2.
\end{equation}
For the two Gaussian proposals with covariance $\gamma s \bfI_d$,
\[
 \Hel^2(q_y,\widehat q_y)
 =1-\exp\bigl(-\gamma s\|e(y)\|^2/8\bigr)
 \le\min\{1,s\|e(y)\|^2/4\}.
\]
By \eqref{eq:anchorcoverage} the last expression has expectation at most $B_s$ under $p_\tau$.

For the acceptance probabilities, $u\mapsto\exp(u/2)$ is $1/2$-Lipschitz on $(-\infty,0]$. Cauchy--Schwarz therefore gives
\[
 (\sqrt{a_y(x)}-\sqrt{\widehat a_y(x)})^2
 \le\tfrac14\int_0^1 |w_y(x,t)-\widehat w_y(x,t)|^2\,dt.
\]
With $x=X^q$, $y=Y$ in \eqref{eq:querypair}, both integrands are projections onto $[-tA,0]$. Using the diameter of the interval and nonexpansiveness of projection, we obtain
\begin{align*}
 |w_Y(X^q,t)-\widehat w_Y(X^q,t)|^2
 &\le\min\{t^2A^2,|\langle H,e(V_t)-e(Y)\rangle|^2\}\\
 &\le 2\min\{A^2,|\langle H,e(V_t)\rangle|^2\}
      +2\min\{A^2,|\langle H,e(Y)\rangle|^2\}.
\end{align*}
Multiplying by $\ind_{\mathcal C}$ and integrating, we apply Tonelli's theorem and Lemma~\ref{lem:query} at $t$ and at $0$ to obtain
\[
 \E\!\left[\ind_{\mathcal C}\bigl(\sqrt{a_Y(X^q)}-\sqrt{\widehat a_Y(X^q)}\bigr)^2\right] \le 10^4B_s.
\]
Substituting both estimates into \eqref{eq:unnormalized} and adding the contribution from the exceptional inputs gives
\[
 \E\Hel^2(\overline K_Y,\widehat K_Y)
 \le \bigl[3+8\exp(1)+4\exp(1)\cdot10^4\bigr] B_s
 \le 2\cdot10^5 B_s.
\]

For $s\le1/(512d)$ we have $d-1/(256s)\le-1/(512s)\le-1/(512ds)$. Squaring the Hellinger triangle inequality and using \eqref{eq:bias} and \eqref{eq:clipped-stability} proves \eqref{eq:explicit-local} at unit variance. At general $\lambda$, divide the state by $\sqrt\lambda$ and the variance increment by $\lambda$. The normalized score estimate at $z$ is $\sqrt\lambda\,\widehat S_\lambda(\sqrt\lambda z)$, with mean-square error $\lambda\varepsilon_\lambda^2$. Under the same transformation the guard, $A$ and the correction in \eqref{eq:algorithm-W} are unchanged, so the normalized kernel is the image of the original kernel under scaling. Hellinger distance is invariant under this bijection and $s\lambda=v$, which gives \eqref{eq:explicit-local}.
Thus Lemma~\ref{thm:local} holds with $c_0=c_1=1/512$ and $C_1=10^6$.
\end{proof}

\subsection{The covering refinement}\label{app:cover-refinement}

The reduction \eqref{eq:direction-reduction} averages over a uniform direction.
To exploit this averaging when the support has a small cover, we first estimate the trace
of the posterior covariance. We include the argument for the trace bound
of~\cite[Corollary E.4(1)]{chen2026} to track the constants in the step size.

\begin{lemma}\label{lem:cover}
Write $D_1=D_1(\mu)$ for the covering parameter of the rescaled data.
For $X=U+Z$ as in Appendix~\ref{app:v2-analysis-moments} and every integer $p\ge1$,
\[
 \E\exp(\tr C(X)/64)\le\exp(D_1),\qquad
 \|\tr C(X)\|_{L^p}\le64(D_1+p).
\]
\end{lemma}
\begin{proof}
Suppose $n$ balls of radius $u$ centered at $a_1,\ldots,a_n$ cover the support.
Let $a$ be the first center within distance $u$ of $U$ and let $\widehat a(X)$ be
a center nearest to $X$, with ties resolved by the smallest index.
For $w=\widehat a(X)-a$ the nearest-center property implies
\[
 \|w\|^2\le2\langle w,U-a+Z\rangle.
\]
Let $M$ be the maximum of zero and the projections of $Z$ onto
$(a_j-a)/\|a_j-a\|$ for all $j$ with $a_j\ne a$.
Conditional on $U$, each of at most $n-1$ projections is standard normal.
Bounding the exponential of the maximum by a sum yields
\[
 \E[\exp(M^2/4)\mid U]\le1+(n-1)\sqrt2\le n\sqrt2.
\]
Since $\|w\|\le 2u+2M$, we have
$\|U-\widehat a(X)\|^2\le(3u+2M)^2\le18u^2+8M^2$.
The conditional mean minimizes squared error, so
$\tr C(X)\le\E[\|U-\widehat a(X)\|^2\mid X]$.
Conditional Jensen's inequality and Cauchy--Schwarz give
\begin{align*}
 \log\E\exp(\tr C(X)/64)
 &\le\tfrac12\log\E\exp(\|U-\widehat a(X)\|^2/32)\\
 &\le\tfrac14\log2+\tfrac12\log n+\tfrac9{32}u^2
 \le 1\vee(\log n+u^2).
\end{align*}
Independently, \eqref{eq:baseexp} bounds the same log moment by $d$ even
when no finite cover exists. Taking the infimum over covers and using
\eqref{eq:cover-dimension} now proves the first assertion.
By Markov's inequality,
$\Prob(\tr C(X)>64(D_1+t))\le\exp(-t)$ for $t\ge0$.
Thus $\tr C(X)$ is stochastically dominated by $64(D_1+W)$ with
$W$ exponential of mean one. Minkowski's inequality and
$\|W\|_{L^p}=(p!)^{1/p}\le p$ give the second assertion.
\end{proof}

\begin{lemma}\label{lem:sphere}
If $E$ is uniform on the unit sphere and independent of $X\sim p_1$, then for any integer $p\ge2$,
\[
 \|E^TC(X)E\|_{L^p}\le128\frac{p(D_1+p)}{d+p}=:M_p .
\]
\end{lemma}
\begin{proof}
Condition on $X$ and write $c_1,\ldots,c_d$ for the eigenvalues of $C(X)$.
If $w=\sum_i c_i>0$, rotational invariance and convexity with weights $c_i/w$ give
\[
 \E[(E^TC(X)E)^p\mid X]\le w^p \E[E_1^{2p}],\qquad
 \E[E_1^{2p}]=\prod_{j=0}^{p-1}\frac{2j+1}{d+2j},
\]
where $E_1$ is the first coordinate of $E$. The inequality also holds when $w=0$.
To see the identity, take $R$ to be the norm of a standard Gaussian vector in $\R^d$
independent of $E$. Then $RE_1$ is standard normal, so
$\E[E_1^{2p}]=\E[(RE_1)^{2p}]/\E[R^{2p}]$.
The factors in the product are nondecreasing in $j$, hence
\[
 \bigl(\E[E_1^{2p}]\bigr)^{1/p}\le\frac{2p-1}{d+2p-2}\le\frac{2p}{d+p}.
\]
Taking the $L^p$ norm of $w=\tr C(X)$ and applying Lemma~\ref{lem:cover} proves the bound.
\end{proof}

\begin{proposition}[High-moment bias bound]\label{prop:moment-bias}
Suppose $0<s\le1/(256d)$ and $\ell=1/((d+1)s)\ge4M_p$ for some integer $p\ge2$.
Then
\[
 \E_{Y\sim p_\tau}\Hel^2(\rho_Y,\overline K_Y)\le4\cdot2^{-p}.
\]
\end{proposition}
\begin{proof}
For $B=E^TC(X)E$ as in Lemma~\ref{lem:sphere},
$(B-\ell)_+^2\le\ell^{2-p}B^p$, so
$\|(B-\ell)_+\|_{L^2}\le\ell(M_p/\ell)^{p/2}\le\ell\,2^{-p}$.
By \eqref{eq:tilt} and \eqref{eq:direction-reduction},
\[
 \E\Hel^2(\rho_Y,\overline K_Y)
 \le \E\beta_Y(X)
 \le \tfrac12\exp(d\eta)\,\eta\sqrt{d(d+2)}\,\ell\,2^{-p}.
\]
The coefficient of $2^{-p}$ is at most four since $d\eta\le1/128$,
$\sqrt{d(d+2)}\le\sqrt3d$ and $d\eta\ell=d/((d+1)(1-s))\le2$.
\end{proof}

\subsection{Proof of the main sampling theorem}\label{app:v2-analysis-schedule}

\begin{proof}[Proof of Theorem~\ref{cor:accuracy}]
For either grid, \eqref{eq:common-schedule} gives
\[
 R:=\log(T/a)=\log\!\left(\frac{4096d(1+M_2^2)}{\delta^4}\right)
 \le C_R L,\qquad C_R=8,\qquad s_k=s:=1-e^{-R/K}\le R/K .
\]
Write $Q^\circ$ for the output law of the uncapped chain started at $p_T$.
In \eqref{eq:chain}, $\rho_{k,y}$ is the law $\rho_y$ of Section~\ref{sec:algorithm}
with $(\lambda,\eta)=(\lambda_k,\eta_k)$, so the forward increment from
$\lambda_k$ to $\lambda_{k+1}$ is independent of the state at $\lambda_k$.
With $\varepsilon_k=\varepsilon_{\lambda_k}$ as in Section~\ref{sec:global}
and $Y\sim p_{\lambda_{k+1}}$, put
\[
 b_k=\E\Hel^2\bigl(\rho_{k,Y},
       \widehat K_{\lambda_k,\eta_k}(Y,\cdot)\bigr).
\]
By \eqref{eq:chain} and contraction under marginalization,
$\TV(Q^\circ,p_a)\le(14\sum_{k=0}^{K-1} b_k)^{1/2}$.
We will show on each grid that
\begin{equation}\label{eq:grid-error}
 \sum_{k=0}^{K-1} b_k
 \le C\sum_{k=0}^{K-1}v_k\varepsilon_{\lambda_k}^2
       +\delta^2/(14\cdot16^2).
\end{equation}

\emph{Basic grid.}
With $K=\lceil C_*dL^2\rceil$ we have $s\le C_R/(C_*dL)$.
For sufficiently large $C_*$, Lemma~\ref{thm:local} applies and the
sum of its exponential terms is bounded by
$C_1K\exp(-c_1 C_*L/C_R)$.
Since $\log K+2\log(1/\delta)\le C L+\log C_*$ for $C_*\ge1$,
enlarging $C_*$ makes this sum at most $\delta^2/(14\cdot16^2)$.

\emph{Covering grid.}
Now $K=\lceil C_*FL\rceil$, where $F=d+L\min\{d,D_*+L\}$.
We use the stability estimate \eqref{eq:clipped-stability} before
adding the bias. For each $k$, divide space by $\sqrt{\lambda_k}$.
The normalized prior has covering parameter $D_{\lambda_k}(\mu)\le D_*$
at variance one, since scaling takes a ball of radius $u$ to one of
radius $u/\sqrt{\lambda_k}$ and $\lambda_k\ge a$.

Take $C_*=B A_0^2$ with $B,A_0\ge1$ and $p=\lceil A_0 L\rceil$.
By Lemma~\ref{lem:sphere}, the directional moment bound $M_p$ at
every level satisfies
\[
 (d+1)M_p
 \le C A_0^2\frac{dL(D_*+L)}{d+L}
 \le C A_0^2 L\min\{d,D_*+L\}.
\]
The last inequality uses $D_*\le d$. Since $F\ge d+L$ and
$1/s\ge B A_0^2 F/C_R$, a universal choice of $B$ ensures
\[
 s\le\frac1{256d},\qquad
 \ell=\frac1{(d+1)s}\ge4M_p,\qquad
 d-\frac1{256s}\le-2p.
\]
Proposition~\ref{prop:moment-bias} bounds the squared Hellinger
bias by $4\cdot2^{-p}$. Combining it with \eqref{eq:clipped-stability}
by the triangle inequality and rescaling as in the proof of
Proposition~\ref{prop:explicit-local}, we obtain
\[
 b_k\le C\bigl(v_k\varepsilon_{\lambda_k}^2+2^{-p}\bigr).
\]
Since $F\le d(1+L)$, we have
$\log K+2\log(1/\delta)\le C L+\log B+2\log A_0$.
With $B$ fixed, $p\ge A_0 L$ makes $CK2^{-p}$ small enough for
\eqref{eq:grid-error} for every sufficiently large $A_0$.

\emph{Endpoints and query cap.}
Coupling $U$ with $U+\sqrt a Z$ gives $\BL(\mu,p_a)\le\sqrt{ad}=\delta/8$.
Convexity of relative entropy in its first argument and Pinsker's
inequality give
\[
 \KL(p_T\|\N(0,T\bfI_d))\le\frac{\E\|U\|^2}{2T},
 \qquad
 \TV(p_T,\N(0,T\bfI_d))\le\frac{M_2}{2\sqrt T}\le\frac\delta{16}.
\]
A change in the initial law costs at most this much in output TV.
Corollary~\ref{cor:cap} adds at most $\zeta=\delta/16$ for the cap.
Using \eqref{eq:grid-error} and $v_k\le\eta_k$, we conclude that
\[
 \BL(\mu,Q)
 \le\frac\delta8+2\left(\frac{3\delta}{16}
     +C\Bigl(\sum_{k=0}^{K-1}\eta_k\varepsilon_{\lambda_k}^2\Bigr)^{1/2}\right),
\]
which implies \eqref{eq:BL}. On either grid $K\ge L$, so
$B_{K,\zeta}=O(K)$, giving both query bounds.
\end{proof}

\subsection{Uniform posterior covariance bounds}\label{app:uniform}
For sufficiently small relative steps, \eqref{eq:cov-extra} makes the exact
correction nonpositive along every proposal segment. For instance, a log-concave
prior satisfies \eqref{eq:cov-extra} by log-concavity of its Gaussian
convolution and the scaled identity \eqref{eq:posterioridentity}
(see also the discussion after Assumption~4.5 in~\cite{chen2026}).

\begin{corollary}\label{cor:structured}
Let $0<\delta<1/4$ and let $M_2^2$ be a supplied finite upper bound on $\E\|U\|^2$.
With $a,T,L$ as in \eqref{eq:common-schedule}, fix a sufficiently large universal
$C_*$ and set $K=\lceil C_*(d+L)L\rceil$ and $\lambda_k=a(T/a)^{k/K}$.
Let $Z\sim\N(0,\bfI_d)$ be independent of $U\sim\mu$. Suppose that for every
$\lambda=\lambda_k$ with $0\le k<K$ and every $x\in\R^d$,
\begin{equation}\label{eq:cov-extra}
 \Cov(U\mid U+\sqrt\lambda Z=x)\preceq\lambda \bfI_d .
\end{equation}
Then the sampler of Theorem~\ref{cor:accuracy} on this grid satisfies
\eqref{eq:BL} with at most $C(d+L)L$ score queries on every run.
\end{corollary}
\begin{proof}
Use $b_k$ and $C_R$ from Appendix~\ref{app:v2-analysis-schedule}. In normalized coordinates $C(x)\preceq \bfI_d$. When $s\le1/(d+1)$,
$\ell\ge1$, so \eqref{eq:hessian} gives $\nabla^2 h_y\preceq0$.
Thus $W_y(x,t)\le0$ and \eqref{eq:tilt} gives $\overline K_y=\rho_y$.
Here $s\le C_R/[C_*(d+L)]$, so we can require $s\le1/(256d)$
and apply \eqref{eq:clipped-stability}. Returning to the original
scale yields
\[
 b_k\le 2\cdot10^5\left(v_k\varepsilon_{\lambda_k}^2+
      \exp\left(d-\frac{C_*(d+L)}{256C_R}\right)\right).
\]
Since $\log K+2\log(1/\delta)\le C L+\log C_*$, the sum of the exponential terms meets
\eqref{eq:grid-error} for all sufficiently large $C_*$. The choice of $C_*$
is independent of $\mu$. The endpoint and budget estimates in
Appendix~\ref{app:v2-analysis-schedule} apply without change.
\end{proof}

\subsection{Comparison with FORS}\label{sec:vp}
We compare the two upper bounds at the same smoothing variance $a$.
For an independent $Z\sim\N(0,\bfI_d)$ the variance-preserving (VP) law at level $u>0$ is
$\nu_u^{\rm VP}=\mathcal L((U+\sqrt u Z)/\sqrt{1+u})$. Write
$s_u^{\rm VP}=\nabla\log\nu_u^{\rm VP}$ and denote its estimate by $\widehat s_u^{\rm VP}$. Let
$E(u)=\E_{\nu_u^{\rm VP}}\|\widehat s_u^{\rm VP}-s_u^{\rm VP}\|^2$.
A change of scale gives
\begin{equation}\label{eq:VP-errors}
 \widehat S_u(x)=\frac{\widehat s_u^{\rm VP}(x/\sqrt{1+u})}{\sqrt{1+u}},
 \qquad
 \varepsilon_u^2=\frac{E(u)}{1+u}.
\end{equation}
Thus our score term under the square root in \eqref{eq:BL} is
$\sum_{k=0}^{K-1}\eta_k E(\lambda_k)/(1+\lambda_k)$.

For FORS~\cite[Section~4.2 and Corollary~4.4]{chen2026}, fix the clipping
threshold $B=1$. Take $\xi=c\delta$ for a small universal $c>0$ and
$G_{\rm F}=C_0(D_*+L)L$. Start at $u_1=a$ and take
$u_{j+1}=(1+1/G_{\rm F})u_j$ up to the first $m$ with
$u_m\ge (1+M_2^2)/\xi^2$. Put $\sigma_j^2=u_j/(1+u_j)$ for
$1\le j\le m$. The contraction factor from $u_j$ to $u_{j+1}$ is
$\alpha_j=\sqrt{(1+u_j)/(1+u_{j+1})}$, so the VP reverse step is
\[
 h_j=\alpha_j^{-2}-1
     =\frac{u_{j+1}-u_j}{1+u_j}=\frac{\sigma_j^2}{G_{\rm F}}
 \qquad(1\le j<m).
\]
At the first level the covering parameter is $D_a(\mu)\le D_*$.
For $C_0\ge1$, the stopping rule gives $m-1\le C G_{\rm F}L$,
hence $H:=\log(m/\xi^2)\le CL+\log C_0$.
For a sufficiently large universal $C_0$, the ratio
$\sigma_j^2/h_j=G_{\rm F}$ exceeds the multiple of $D_*H+H^2$ required
by \cite[Proposition~F.3]{chen2026} with local tolerance $\xi^2/m$.
By convexity, the initialization error satisfies
$\KL(\nu_{u_m}^{\rm VP}\|\N(0,\sigma_m^2 \bfI_d))\le M_2^2/(2u_m)\le\xi^2/2$.

The proposal uses the score at $u_{j+1}$ and the correction also uses the
score at $u_j$. To apply \cite[Eq.~(40)]{chen2026}, divide the observation
at $u_{j+1}$ by $\alpha_j$. The noise variance becomes
$\sigma_{j+1}^2/\alpha_j^2$, while the mean-square score error becomes
$\alpha_j^2 E(u_{j+1})$ by the change of scale in \eqref{eq:VP-errors}.
The two factors of $\alpha_j$ cancel in the product.
For the uncapped output law $Q_{\rm F}^\circ$ in VP coordinates,
\cite[Propositions~F.2--F.3]{chen2026}, $\KL\le\chi^2$ and the KL chain rule give
$\KL(\nu_a^{\rm VP}\|Q_{\rm F}^\circ)\le C(\xi^2+\mathcal R_{\rm F})$, where
\[
 \mathcal R_{\rm F}
 =\sum_{j=1}^{m-1} h_j
 \left(E(u_j)+\frac{\sigma_{j+1}^2}{\sigma_j^2}E(u_{j+1})\right)
 \le 3\max_{1\le j\le m}E(u_j)\sum_{j=1}^{m-1}h_j .
\]
Indeed $\sigma_{j+1}^2/\sigma_j^2\le1+1/G_{\rm F}\le2$. Since $0<h_j\le1$, we have $h_j\le2\log(1+h_j)$, so
$\sum_j h_j\le2\log((1+u_m)/(1+a))=O(L)$, using the first crossing
of the threshold. The same argument bounds $\sum_k\eta_k/(1+\lambda_k)$
on our grid since $\eta_k/(1+\lambda_k)\le e^{R/K}-1\le1$ with $R=\log(T/a)$. Hence $E(u)\le c\delta^2/L$ at the levels queried by
each method suffices for an $O(\delta)$ score contribution.

By \cite[Theorem~3.1]{chen2026}, the total number of marks is
$O(m+\log(1/\xi))$ with probability at least $1-\xi$.
Each mark costs a constant number of queries,
with one cached score per step, so capping at this order costs
at most $\xi$ in TV. Multiplying the output by $\sqrt{1+a}$ maps
the comparison law to $p_a$. Pinsker's inequality and
$\BL(p_a,\mu)\le\delta/8$ then give $O(\delta)$ BL error with a
deterministic cap of $O((D_*+L)L^2)$ queries.

Omitting universal prefactors, the ratio of the bound in \eqref{eq:complexity}
to $(D_*+L)L^2$ is $d/[L(D_*+L)]+\min\{1,d/(D_*+L)\}$. Since $D_*\le d$,
the ratio tends to zero exactly when $d=o(L)$.
For fixed $d,M_2$, the general FORS bound grows as $L^3$ and
the bound in \eqref{eq:complexity} as $L^2$. If $D_*$ stays bounded while
$d/L^2\to\infty$, the two expressions have orders $L^3$ and $dL$,
respectively, so the FORS bound is smaller in that regime.

\section{Approximate affine support}\label{app:v2-approx}

\subsection{Score discrepancy under the reference law}

Use the orthonormal coordinates of Section~\ref{sec:approx}, in which
$E=\R^r\times\{0\}$. For a reference law $\nu$ on $\R^r$, let $\nu_E$
be its image under $z\mapsto(z,0)$. Write
\[
 \nu_\lambda=\nu*\N(0,\lambda \bfI_r),\qquad
 s_\lambda=\nabla\log\nu_\lambda,\qquad
 q_\lambda=\nu_E*\N(0,\lambda \bfI_d)
           =\nu_\lambda\otimes\N(0,\lambda \bfI_{d-r}).
\]
For Theorem~\ref{sub:thm:main} we take $\nu=\mathcal L(Z)$, where
$(Z,R)\sim\mu$. The coupling with $(Z,0)$ gives
\begin{equation}\label{sub:eq:projection}
 \BL(\nu_E,\mu)\le\E\|R\|\le\rho,\qquad \rho^2=\E\|R\|^2.
\end{equation}
In the contamination model we will take $\nu_E$ to be the clean
component instead.

When $A\sim\nu_\lambda$ and $B\sim\N(0,\lambda \bfI_{d-r})$ are independent,
$(A,B)$ has law $q_\lambda$. The first $r$ coordinates
$S_\lambda^\parallel(A,B)$ of the exact ambient score may differ
from $s_\lambda(A)$, with mean squared discrepancy
\begin{equation}\label{sub:eq:Jq}
 J_q(\lambda)=\E_{(A,B)\sim q_\lambda}
        \|S_\lambda^\parallel(A,B)-s_\lambda(A)\|^2 .
\end{equation}
We put $q_\lambda$ first in the relative entropy so that its
dissipation controls the expectation in \eqref{sub:eq:Jq}.

\begin{lemma}\label{sub:lem:heat}
For $0<a<T$, if $\KL(q_a\|p_a)<\infty$, then
\begin{equation}\label{sub:eq:energy}
 \int_a^T J_q(\lambda)\,d\lambda
 \le\int_a^T \E_{q_\lambda}
      \|\nabla\log q_\lambda-S_\lambda\|^2\,d\lambda
 \le 2\KL(q_a\|p_a).
\end{equation}
For the projected law $\nu_E=\mathcal L(Z,0)$ and every $\lambda>0$,
\begin{equation}\label{sub:eq:KL}
 \KL(q_\lambda\|p_\lambda)\le\frac{\rho^2}{2\lambda}.
\end{equation}
\end{lemma}
\begin{proof}
The first inequality in \eqref{sub:eq:energy} follows by retaining only
the first $r$ coordinates of the score difference. We prove the second
by localizing the relative de Bruijn identity~\cite[Proposition~2.1]{hirata2012}.
Write $\mathcal H_\lambda=\KL(q_\lambda\|p_\lambda)$. Convolution
with $\N(0,(\lambda-a)\bfI_d)$ sends $q_a,p_a$ to $q_\lambda,p_\lambda$,
so data processing gives $\mathcal H_\lambda\le \mathcal H_a$ for $\lambda>a$.

Write $\Delta$ for the spatial Laplacian. With $p=p_\lambda$, $q=q_\lambda$ and $\phi(u)=u\log u-u+1$, the
function $f_\lambda=p\phi(q/p)$ is nonnegative and integrates to
$\mathcal H_\lambda$. For $\lambda>0$, both densities are smooth,
strictly positive solutions of the heat equation
$\partial_\lambda p=\Delta p/2$. The chain rule and $\phi''(u)=1/u$ give
\[
 \left(\partial_\lambda-\tfrac12\Delta\right)f_\lambda
 =-\tfrac12 p\,\phi''(q/p)\|\nabla(q/p)\|^2
 =-\tfrac12 q\,\|\nabla\log q-\nabla\log p\|^2.
\]
Choose a smooth, compactly supported radial function $\psi$ with
values in $[0,1]$, equal to one on the unit ball and nonincreasing
in the radius. Multiply by $\psi_n(x)=\psi(x/n)$ and integrate over
$\R^d\times[a,T]$. After two integrations by parts in space the
Laplacian contributes at most
\[
 \frac{\|\Delta\psi\|_\infty}{2n^2}\int_a^T \mathcal H_\lambda\,d\lambda
 \le \frac{\|\Delta\psi\|_\infty(T-a)\mathcal H_a}{2n^2}
\]
in absolute value. Since $\psi_n\uparrow1$, monotone convergence
at both endpoints and in the score integral gives the full integral
in \eqref{sub:eq:energy} as $2(\mathcal H_a-\mathcal H_T)$.

For the projection, compare two joint laws with the same latent
$(Z,R)\sim\mu$ and conditional observations drawn from
$\N((Z,0),\lambda \bfI_d)$ and $\N((Z,R),\lambda I_d)$, respectively.
The joint relative entropy is $\E\|R\|^2/(2\lambda)$ by the Gaussian
translation formula. Marginalizing the latent pair proves
\eqref{sub:eq:KL}.
\end{proof}

\subsection{Clipping the lifted score}

Let $G\sim\N(0,\bfI_{d-r})$ be drawn once per trajectory. We write
$\widetilde s_\lambda^G$ for the lifted field in use and measure its
conditional error by
\[
 \widetilde\varepsilon_{\lambda,G}^2
 =\int_{\R^r}\|\widetilde s_\lambda^G(z)-s_\lambda(z)\|^2
     \nu_\lambda(z)\,dz .
\]
Write $\widehat S_\lambda^\parallel$ for the first $r$ components of
$\widehat S_\lambda$ in the coordinates of Section~\ref{sec:approx}.
The raw lift evaluates $\widehat S_\lambda^\parallel(z,\sqrt\lambda G)$.
A small $\rho$ alone gives no uniform bound on $q_\lambda/p_\lambda$
(Proposition~\ref{sub:prop:counter}), so the raw lift may have
infinite mean-square error after averaging over $G$. For
Theorem~\ref{sub:thm:main} we instead use
\begin{equation}\label{sub:eq:clippedlift}
 \widetilde s_\lambda^G(z)=
 \operatorname{Proj}_{M/\sqrt\lambda}
 \bigl(\widehat S_\lambda^\parallel(z,\sqrt\lambda G)\bigr),
\end{equation}
where $M\ge1$ and $\operatorname{Proj}_u$ is Euclidean projection onto the
closed ball of radius $u$ centered at zero in $\R^r$. This projection
acts on the score before Algorithm~\ref{alg:kernel} clips the scalar
acceptance correction.

\begin{lemma}\label{sub:lem:clip}
For $\nu=\mathcal L(Z)$, the field in \eqref{sub:eq:clippedlift} satisfies
\begin{equation}\label{sub:eq:clipbound}
 \E_G\widetilde\varepsilon_{\lambda,G}^2
 \le 6\varepsilon_\lambda^2
 +12M^2\frac{\rho^2}{\lambda^2}+3J_q(\lambda)
 +\frac{48}{\lambda}\exp\left(r-\frac{M^2}{16}\right).
\end{equation}
\end{lemma}
\begin{proof}
Under $q_\lambda$, write $\Pi=\operatorname{Proj}_{M/\sqrt\lambda}$
and evaluate the ambient scores at $(A,B)$ and $s_\lambda$ at $A$.
Since $B$ has the law of $\sqrt\lambda G$ independently of $A$,
the left side of \eqref{sub:eq:clipbound} is the mean squared norm of
\[
 \underbrace{\Pi(\widehat S_\lambda^\parallel)
            -\Pi(S_\lambda^\parallel)}_{f}
 +\bigl(\Pi(S_\lambda^\parallel)-\Pi(s_\lambda)\bigr)
 +\bigl(\Pi(s_\lambda)-s_\lambda\bigr).
\]
Since projection is nonexpansive, the middle term has mean squared
norm at most $J_q(\lambda)$ and
$\E_{p_\lambda}\|f\|^2\le\varepsilon_\lambda^2$. To change the law
in the latter bound, use $\|f\|_\infty\le2M/\sqrt\lambda$.
Splitting $f\sqrt{q_\lambda}$ into
$f\sqrt{p_\lambda}$ and $f(\sqrt{q_\lambda}-\sqrt{p_\lambda})$ yields
\begin{align*}
 \E_{q_\lambda}\|f\|^2
 &\le 2\E_{p_\lambda}\|f\|^2+
     4\|f\|_\infty^2\Hel^2(q_\lambda,p_\lambda)\\
 &\le 2\varepsilon_\lambda^2+4M^2\rho^2/\lambda^2,
\end{align*}
where the last line follows from \eqref{sub:eq:KL} and
$2\Hel^2(q,p)\le\KL(q\|p)$, obtained by integrating
$-\log u\ge1-u$ at $u=\sqrt{p/q}$ under $q$.

For the last term, represent $A=Z+\sqrt\lambda\,\xi$ with
$\xi\sim\N(0,\bfI_r)$ independent of $Z$. Differentiating the Gaussian
convolution gives $\sqrt\lambda\,s_\lambda(A)=-\E[\xi\mid A]$.
For $V_s=\lambda\|s_\lambda(A)\|^2$, conditional Jensen's inequality gives
$\E e^{V_s/8}\le(4/3)^{r/2}$. Since
$u\ind_{\{u>M^2\}}\le16e^{u/8-M^2/16}$ for $u\ge0$,
\[
 \E\|\Pi(s_\lambda)-s_\lambda\|^2
 \le \lambda^{-1}\E[V_s\ind_{\{V_s>M^2\}}]
 \le \frac{16}{\lambda}e^{r-M^2/16}.
\]
Bounding the squared norm of the sum by three times the sum of
squared norms proves \eqref{sub:eq:clipbound}.
\end{proof}

\subsection{Sampling on a randomly shifted grid}

An error profile supported on a fixed finite grid has zero integral,
regardless of its values on the grid. A common random shift in log
variance preserves the relative step size while averaging the risk
over the full interval.

\begin{lemma}\label{sub:lem:grid}
Fix $0<a<T$ and an integer $K\ge1$ with $h=\log(T/a)/K\le\log2$.
Draw $\Theta\sim\operatorname{Unif}[0,1]$ independently of $G$ and set
\[
 \lambda_k=ae^{(k+\Theta)h}\quad(0\le k\le K),\qquad
 \eta_k=(e^h-1)\lambda_k\quad(0\le k<K).
\]
For every nonnegative measurable $F$ on $[a,T]$,
\begin{equation}\label{sub:eq:grid}
 \E_\Theta\sum_{k=0}^{K-1}\eta_k F(\lambda_k)
 =\frac{e^h-1}{h}\int_a^T F(\lambda)\,d\lambda
 \le 2\int_a^T F(\lambda)\,d\lambda .
\end{equation}
All queried levels $\lambda_0,\ldots,\lambda_{K-1}$ lie in $[a,T]$.
The endpoint variances satisfy $\lambda_0\in[a,2a]$ and $\lambda_K\in[T,2T]$.
\end{lemma}
\begin{proof}
Substituting $\lambda=ae^{(k+\theta)h}$ in the integral over
$\theta\in[0,1]$ gives $d\theta=d\lambda/(h\lambda)$. The $k$th
term therefore integrates $F$ over $[ae^{kh},ae^{(k+1)h}]$ with
factor $(e^h-1)/h\le e^h\le2$. Summing over $k$ proves the claim.
\end{proof}

\Needspace{18\baselineskip}
\begin{proposition}[Sampling from a lifted field]\label{sub:thm:energytransfer}
Let $\nu$ be a law on $\R^r$ with supplied bound
$\int\|z\|^2\,d\nu(z)\le M_2^2$. For $0<\delta<1/4$, take $a,T,L$
from \eqref{eq:geometric-parameters} and $K=\lceil C_{\rm grid}rL^2\rceil$
for a sufficiently large universal $C_{\rm grid}$. Suppose
$(\lambda,g,z)\mapsto\widetilde s_\lambda^g(z)$ is finite-valued
and Borel on $[a,T]\times\R^{d-r}\times\R^r$, with
\[
 \widetilde{\mathcal E}_{a,T}
 :=\int_a^T \E_G\widetilde\varepsilon_{\lambda,G}^2\,d\lambda<\infty.
\]
Run Algorithm~\ref{alg:kernel} in dimension $r$ on the grid of
Lemma~\ref{sub:lem:grid}, keeping $(\Theta,G)$ fixed and using
$\widetilde s_{\lambda_k}^G$ for $k=K-1,\ldots,0$. Start from
$\N(0,\lambda_K \bfI_r)$ and impose \eqref{eq:budget} with $\zeta=\delta/32$
on the entire trajectory. After embedding the result in $E$,
the output law $Q$ satisfies
\begin{equation}\label{sub:eq:lifted-output}
 \BL(Q,\mu)\le\BL(\nu_E,\mu)+\delta/2+
 C\sqrt{\widetilde{\mathcal E}_{a,T}}.
\end{equation}
For either the raw or the clipped lift, each field evaluation uses one
ambient query, so every run uses at most $CrL^2$ ambient queries.
\end{proposition}
\begin{proof}
The risk is measurable in $(\lambda,g)$ by integration of a
nonnegative Borel function. Since $\Theta$ and $G$ are independent,
we can apply \eqref{sub:eq:grid} for each $G$ and use Tonelli's theorem
to obtain
\begin{equation}\label{sub:eq:discreteenergy}
 \E_{\Theta,G}\sum_{k=0}^{K-1}
 \eta_k\widetilde\varepsilon_{\lambda_k,G}^2
 =\frac{e^h-1}{h}\widetilde{\mathcal E}_{a,T}
 \le2\widetilde{\mathcal E}_{a,T}.
\end{equation}
Thus for almost every pair $(\Theta,G)$, conditioning gives fixed
fields with finite error at every queried level. Use fresh random
seeds independent of $(\Theta,G)$ to generate the chain. Conditional
on the pair, the initial covariance is $\lambda_K \bfI_r$. On the proposal branch with $A>0$,
the sampler draws $J$ conditionally on the past and the proposal
from $\Pois(A/2)$ before comparing $J$ with the remaining budget.
Here $A$ is computed in dimension $r$ as in Algorithm~\ref{alg:kernel}. All steps
are measurable, and the uncapped algorithm terminates almost surely
by Lemma~\ref{thm:cost}. Summing over the possible numbers
of attempts therefore gives a measurable output kernel.

The relative step $s=1-e^{-h}$ is independent of the phase. Since
$\log(T/a)\le8L$, we have $s\le h\le8/(C_{\rm grid}rL)$, so $h\le\log2$ and
$s\le c_0/r$ for large enough $C_{\rm grid}$. Let $Q_0^{\Theta,G}$ be the
conditional output law in $\R^r$ before embedding. Theorem~\ref{thm:global},
with $v_k\le\eta_k$, gives
\begin{align}
 \TV(Q_0^{\Theta,G},\nu_{\lambda_0})
 &\le\TV(\N(0,\lambda_K \bfI_r),\nu_{\lambda_K})+\zeta \notag\\
 &\quad+C\left(\sum_{k=0}^{K-1}
   \eta_k\widetilde\varepsilon_{\lambda_k,G}^2
                  +K e^{-c/(rs)}\right)^{1/2}.\label{sub:eq:base}
\end{align}
We may choose $C_{\rm grid}$ so that $C\sqrt{K e^{-c/(rs)}}\le\delta/32$
uniformly, since $c/(rs)\ge cC_{\rm grid}L/8$ and
$\log(K/\delta^2)\lesssim L+\log C_{\rm grid}$.

By convexity of relative entropy for Gaussian translates and
Pinsker's inequality, initialization costs at most
$M_2/(2\sqrt{\lambda_K})\le\delta/32$ in total variation.
Coupling a draw from $\nu$ to its Gaussian perturbation costs at most
$\sqrt{r\lambda_0}\le\sqrt{2ra}\le\delta/8$ in bounded-Lipschitz
distance. Using $\BL\le2\TV$ in \eqref{sub:eq:base} bounds the combined
contribution of initialization, smoothing, the query cap and the
exponential remainder by $2(3\delta/32)+\delta/8<\delta/2$.
Each admissible test function restricts to an admissible function
on $E$. Average its conditional expectation difference, apply
Jensen's inequality to the square root of the weighted risk and
use \eqref{sub:eq:discreteenergy}. Taking the supremum over test
functions and adding $\BL(\nu_E,\mu)$ proves
\eqref{sub:eq:lifted-output}. The cap
$B_{K,\zeta}=O(K+\log(1/\zeta))$ holds for every seed and phase.
\end{proof}

\Needspace{10\baselineskip}
\subsection{General residuals and exact scores}

\begin{proof}[Proof of Theorem~\ref{sub:thm:main}]
Take $\nu=\mathcal L(Z)$ and use \eqref{sub:eq:clippedlift}. Integrating
Lemma~\ref{sub:lem:clip} and using
$\int_a^T J_q(\lambda)\,d\lambda\le\rho^2/a$ from
Lemma~\ref{sub:lem:heat}, we obtain
\[
 \widetilde{\mathcal E}_{a,T}
 \le 6\mathcal E_{a,T}+(12M^2+3)\rho^2/a
    +48\log(T/a)\exp(r-M^2/16).
\]
The field is jointly Borel by the interval-oracle assumption.
Choose $M^2=C_{\rm clip}(r+L)$ with $C_{\rm clip}$ large enough that the last term
contributes at most $\delta/2$ after taking the square root and
multiplying by the constant in \eqref{sub:eq:lifted-output}.
Such a universal $C_{\rm clip}$ exists since $\log(T/a)\le8L$ and
$\log(1/\delta)\le L$. Now apply Proposition~\ref{sub:thm:energytransfer}
and \eqref{sub:eq:projection}. Substituting $a=\delta^2/(256r)$
gives the geometric term $C\rho\sqrt{r(r+L)}/\delta$.
\end{proof}

\begin{corollary}[Exact ambient scores]\label{cor:exact-geometric}
Under the assumptions of Theorem~\ref{sub:thm:main}, if exact scores
are available on $[a,T]$, the raw lift gives
\[
 \BL(Q,\mu)\le\delta+\rho+C\rho\sqrt r/\delta,\qquad
 N_{\mathrm{queries}}\le CrL^2\quad\text{on every run}.
\]
\end{corollary}
\begin{proof}
For $\widetilde s_\lambda^G(z)=S_\lambda^\parallel(z,\sqrt\lambda G)$,
the product form of $q_\lambda$ gives
$\E_G\widetilde\varepsilon_{\lambda,G}^2=J_q(\lambda)$.
Lemma~\ref{sub:lem:heat} bounds $\widetilde{\mathcal E}_{a,T}$
by $\rho^2/a$. Apply \eqref{sub:eq:lifted-output} and
\eqref{sub:eq:projection} with $\nu=\mathcal L(Z)$.
\end{proof}

\Needspace{13\baselineskip}
\section{Structured residuals and contamination}\label{app:v2-structured}

\subsection{Score transfer under domination}

If the smoothed reference law is dominated by a multiple of the
ambient law, we can transfer the estimation error directly and
dispense with the vector projection in \eqref{sub:eq:clippedlift}.
We retain the scalar clipping in Algorithm~\ref{alg:kernel}.

\begin{proposition}\label{lem:dominated}
Use the reference law, moment bound and grid of
Proposition~\ref{sub:thm:energytransfer}. Under the interval-oracle
assumption, suppose $q_\lambda\le C_\lambda p_\lambda$ on $[a,T]$
for a finite measurable function $C_\lambda\ge1$ with
$\int_a^T C_\lambda\varepsilon_\lambda^2\,d\lambda<\infty$.
With the raw lift $\widetilde s_\lambda^G(z)=
\widehat S_\lambda^\parallel(z,\sqrt\lambda G)$, the sampler
returns a law $Q$ on $E$ satisfying
\begin{equation}\label{eq:dominated-global}
 \BL(Q,\mu)\le\delta+\BL(\nu_E,\mu)+
 C\left(\int_a^T C_\lambda\varepsilon_\lambda^2\,d\lambda
       +\KL(q_a\|p_a)\right)^{1/2}
\end{equation}
with at most $CrL^2$ ambient queries on every run.
\end{proposition}
\begin{proof}
Under $q_\lambda$, write the lifted error as
$(\widehat S_\lambda^\parallel-S_\lambda^\parallel)
+(S_\lambda^\parallel-s_\lambda)$.
Use domination for the first term and \eqref{sub:eq:Jq} for the second
to obtain
\[
 \E_G\widetilde\varepsilon_{\lambda,G}^2
 \le2C_\lambda\varepsilon_\lambda^2+2J_q(\lambda).
\]
Since $\KL(q_a\|p_a)\le\log C_a<\infty$,
Lemma~\ref{sub:lem:heat} yields
\begin{equation}\label{eq:dominated-transfer}
 \widetilde{\mathcal E}_{a,T}\le
 2\int_a^T C_\lambda\varepsilon_\lambda^2\,d\lambda+
 4\KL(q_a\|p_a).
\end{equation}
The raw lift is jointly Borel, so \eqref{sub:eq:lifted-output}
applies.
\end{proof}

\Needspace{16\baselineskip}
\subsection{Conditionally centered residuals}

Return to $\nu=\mathcal L(Z)$ for $(Z,R)\sim\mu$. If $\E[R\mid Z]=0$,
the linear term in the expansion of the conditional second moment of the
likelihood ratio vanishes. The resulting $\chi^2$ bound depends on the
mean squared Frobenius norm of $\Cov(R\mid Z)$. For related moment
comparisons under Gaussian smoothing, see~\cite{chenniles2020}.

\begin{lemma}\label{thm:centered}
Suppose $\E[R\mid Z]=0$ and $\|R\|\le b$ almost surely. Write
$\Sigma(Z)=\E[RR^\top\mid Z]$ and $V_4=\E\tr(\Sigma(Z)^2)$.
Then for every $\lambda>0$,
\begin{align}
 q_\lambda&\le e^{b^2/(2\lambda)}p_\lambda,\label{eq:centered-dom}\\
 \chi^2(p_\lambda\|q_\lambda)&\le
       \frac{e^{b^2/\lambda}}{2\lambda^2}V_4,\label{eq:centered-chi}\\
 \KL(q_\lambda\|p_\lambda)&\le
       \frac{e^{3b^2/(2\lambda)}}{2\lambda^2}V_4.\label{eq:centered-KL}
\end{align}
\end{lemma}
\begin{proof}
Let $A=Z+\sqrt\lambda\,\xi$ with $\xi\sim\N(0,\bfI_r)$ independent of
$(Z,R)$, and let $B\sim\N(0,\lambda \bfI_{d-r})$ be independent of
$(Z,R,\xi)$. The pairs $(A,B)$ and $(A,R+B)$ have laws
$q_\lambda$ and $p_\lambda$, respectively. Conditioning on $A$
and taking the ratio of the transverse Gaussian densities gives
\[
 \Lambda_z(w):=\frac{p_\lambda(z,w)}{q_\lambda(z,w)}
 =\E\left[\exp\left(\frac{\langle w,R\rangle}{\lambda}
      -\frac{\|R\|^2}{2\lambda}\right)\,\middle|\,A=z\right].
\]
Since $A$ and $R$ are independent conditional on $Z$,
$\E[R\mid A]=\E[\E[R\mid Z]\mid A]=0$. Jensen's inequality gives
$\Lambda_z(w)\ge e^{-b^2/(2\lambda)}$ almost everywhere, and
continuity extends the bound to all $(z,w)$.

Take $R'$ conditionally independent of $R$ with the same law
given $A$, using randomness independent of $B$. For almost every
$z$, $\E_B\Lambda_z(B)=1$. Squaring and integrating first in $B$
gives
\[
 \E_B\Lambda_z(B)^2
 =\E\left[\exp\left(\frac{\langle R,R'\rangle}{\lambda}\right)
                 \,\middle|\, A=z\right],
\]
because the Gaussian moment generating function contributes
$\exp(\|R+R'\|^2/(2\lambda))$ before the two squared norms cancel.
For $t=\langle R,R'\rangle/\lambda$ we have $\E[t\mid A]=0$ and
$e^t-1-t\le e^{b^2/\lambda}t^2/2$. By conditional independence,
\[
 \E[\langle R,R'\rangle^2\mid A]
 =\tr(\Sigma_A^2),\qquad
 \Sigma_A=\E[RR^\top\mid A]=\E[\Sigma(Z)\mid A].
\]
The map $H\mapsto\tr(H^2)$ on symmetric matrices is the squared
Frobenius norm, so $\E\tr(\Sigma_A^2)\le V_4$ by Jensen's inequality.
Averaging $\E_B\Lambda_z(B)^2-1$ over $z\sim\nu_\lambda$ now gives
\eqref{eq:centered-chi}.

To put the reference law first, write
$\Lambda=p_\lambda/q_\lambda$ and use \eqref{eq:centered-dom} to get
\[
 \KL(q_\lambda\|p_\lambda)
 \le\chi^2(q_\lambda\|p_\lambda)
 =\E_{q_\lambda}\frac{(\Lambda-1)^2}{\Lambda}
 \le e^{b^2/(2\lambda)}\chi^2(p_\lambda\|q_\lambda).
\]
Substitution proves \eqref{eq:centered-KL}.
\end{proof}

\begin{proof}[Proof of Theorem~\ref{cor:centered-rate}]
For $\lambda\ge a\ge b^2$, Lemma~\ref{thm:centered} allows us to take
$C_\lambda=e^{b^2/(2\lambda)}\le e^{1/2}$ in Proposition~\ref{lem:dominated}
and gives $\KL(q_a\|p_a)\le e^{3/2}V_4/(2a^2)$. Applying
\eqref{eq:dominated-global} with \eqref{sub:eq:projection} and
$a=\delta^2/(256r)$ proves \eqref{eq:centered-final}.
Since $\Sigma(Z)$ is positive semidefinite with trace at most
$b^2$, we have $V_4\le b^2\rho^2\le b^4$. Thus
$b\le c\delta^{3/2}/\sqrt r$ implies both $b^2\le a$ for small
enough $c$ and $r\sqrt{V_4}/\delta^2\le c^2\delta$. Together
with $\rho\le b$ and $\mathcal E_{a,T}\le c\delta^2$ this gives
the asserted $O(\delta)$ error.
\end{proof}

\Needspace{11\baselineskip}
\subsection{Contamination}

\begin{proof}[Proof of Theorem~\ref{thm:contamination}]
Take $\nu$ to be the intrinsic law of the clean component $\nu_E$,
so the supplied moment bound applies to $\nu$. Smoothing
$\mu=(1-\pi)\nu_E+\pi\chi$ gives $p_\lambda\ge(1-\pi)q_\lambda$.
Hence we can take $C_\lambda=(1-\pi)^{-1}$, and
$\KL(q_a\|p_a)\le-\log(1-\pi)$. Each bounded-Lipschitz test
function has absolute value at most one, so
$\BL(\nu_E,\mu)=\pi\BL(\nu_E,\chi)\le2\pi$.
Substitution into \eqref{eq:dominated-global} proves
\eqref{eq:contamination} using only the oracle for $\mu$.
For $\pi\le1/2$ use $(1-\pi)^{-1}\le2$ and
$-\log(1-\pi)\le2\pi$.
\end{proof}

\section{Counterexamples}\label{app:examples}

\subsection{Failure of direct score-error transfer}
Here $\nu_E=\mathcal L(Z,0)$ is the projection of $(Z,R)\sim\mu$ onto
$E=\R\times\{0\}$, and $q_\lambda=\nu_E*\N(0,\lambda \bfI_2)$.
Even when $E$ is the leading principal subspace of a three-point law,
$q_\lambda$ can put much more mass than $p_\lambda$ on sets where the
score estimate is inaccurate.

\begin{proposition}\label{sub:prop:counter}
For every $0<h<1/\sqrt2$ there is a centered, bounded law on $\R^2$
with unique leading principal subspace $E=\R\times\{0\}$ and
$\rho=h$ such that, for every $\lambda>0$,
\[
 \operatorname*{ess\,sup}_{p_\lambda}\frac{q_\lambda}{p_\lambda}
 =\infty.
\]
At any such level and for every $\epsilon>0$, a finite-valued Borel
estimate can satisfy $\varepsilon_\lambda^2\le\epsilon^2$ while the
raw lift has $\E_G\widetilde\varepsilon_{\lambda,G}^2=\infty$.
\end{proposition}
\begin{proof}
Give $(Z,R)$ masses $1/4,1/2,1/4$ at $(-1,h),(0,-h),(1,h)$,
respectively. Its mean is zero and its covariance is
$\operatorname{diag}(1/2,h^2)$, so $E$ is the unique leading principal
subspace and $\E R^2=h^2$. Fix $\lambda>0$. For an independent
$\xi\sim\N(0,1)$, Bayes' rule gives
\[
 b(x)=\Prob(|Z|=1\mid Z+\sqrt\lambda\,\xi=x),\qquad
 \frac{b(x)}{1-b(x)}=e^{-1/(2\lambda)}\cosh(x/\lambda).
\]
Under $q_\lambda$ the second coordinate is independent centered
Gaussian noise. Under $p_\lambda$ it is translated by $h$ or $-h$,
with conditional weights $b(x)$ and $1-b(x)$. Hence
\[
 \frac{p_\lambda(x,w)}{q_\lambda(x,w)}
 =e^{-h^2/(2\lambda)}
   \left[b(x)e^{hw/\lambda}+(1-b(x))e^{-hw/\lambda}\right].
\]
The bracket has minimum $2\sqrt{b(x)(1-b(x))}$ over $w$, which
tends to zero as $x\to\infty$. Both densities are continuous and
strictly positive. We can thus choose pairwise disjoint open balls
$A_n$, $n\ge1$, centered at points with first coordinates tending to infinity and
$q_\lambda/p_\lambda\ge4^n$ throughout $A_n$.

Perturb only the first score coordinate, adding the function
\[
 f=\epsilon\sum_{n=1}^\infty
       \sqrt{\frac{2^{-n}}{p_\lambda(A_n)}}\,\ind_{A_n}.
\]
Disjointness makes $f$ finite everywhere. Yet
$\E_{p_\lambda} f^2=\epsilon^2$ and
$\E_{q_\lambda} f^2\ge\epsilon^2\sum_{n\ge1}2^n=\infty$.
By the Gaussian score identity, the exact first-coordinate score
differs from the score of the smoothed projection by at most
$2/\lambda$, since both posterior means of $Z$ lie in $[-1,1]$.
Adding this bounded discrepancy to $f$ leaves the squared integral
under $q_\lambda$ infinite. That integral is precisely the mean-square
error of the raw lift averaged over $G$.
\end{proof}

\Needspace{23\baselineskip}
\subsection{Infinite one-step KL divergence}
The guard bounds the query count even when the estimated score is large,
but the Gaussian fallback can then have an arbitrarily large mean shift.
Under the mean-square error assumption alone, the forward KL divergence
can be infinite in the setting of the one-step bound \eqref{eq:local}.

\begin{proposition}\label{prop:kl}
Let $d=1$, $\lambda=1$ and let $\mu=\delta_0$ be the point mass at zero. For every $\eta>0$
and $\epsilon>0$ there is a finite-valued Borel score estimate with
$\varepsilon_1^2\le\epsilon^2$ for which
\[
 \E_{Y\sim p_{1+\eta}}\KL\bigl(\rho_Y\|
                \widehat K_{1,\eta}(Y,\cdot)\bigr)=\infty.
\]
\end{proposition}
\begin{proof}
Write $\tau=1+\eta$ and choose $1/(4\tau)\le\beta<1/4$.
For $g(y)=b\exp(\beta y^2)$ and $\widehat S_1(y)=-y+g(y)$, we have
\[
 \E_{p_1} g^2=b^2(1-4\beta)^{-1/2},\qquad
 \E_{p_\tau} g^2=\infty.
\]
Take $b>0$ small enough for the first expectation to be at most
$\epsilon^2$. For $v=\eta/(1+\eta)$ and all sufficiently large
$|y|$, $\sqrt v|\widehat S_1(y)|>2$. On these tails the true
conditional law and the implemented kernel are
\[
 \rho_y=\N((1-v)y,v),\qquad
 \widehat K_{1,\eta}(y,\cdot)=\N((1-v)y+vg(y),v).
\]
Their KL divergence is $vg(y)^2/2$. Its integral on the tails
is infinite because $g$ is bounded on every compact interval.
\end{proof}
\clearpage

\bibliographystyle{unsrtnat}
\bibliography{reference}

\end{document}